\documentclass[10pt]{article} 
\usepackage[preprint]{tmlr}

\usepackage{amsmath,amsfonts,bm}

\def\eqref#1{equation~\ref{#1}}

\def\1{\bm{1}}

\DeclareMathAlphabet{\mathsfit}{\encodingdefault}{\sfdefault}{m}{sl}
\SetMathAlphabet{\mathsfit}{bold}{\encodingdefault}{\sfdefault}{bx}{n}

\usepackage{hyperref}
\usepackage{url}
\usepackage{booktabs}
\usepackage{graphicx}
\usepackage{amsmath}
\usepackage{multirow}
\usepackage{amssymb}
\usepackage{tikz}
\usepackage{xcolor}
\usepackage[most]{tcolorbox}

\usepackage{pgfplots}
\pgfplotsset{compat=1.18}
\usepackage{subcaption}
\usetikzlibrary{arrows.meta, positioning, shapes.geometric, calc}

\definecolor{posgreen}{HTML}{1B7837}
\definecolor{negred}{HTML}{B2182B}
\newcommand{\gain}[1]{\textcolor{posgreen}{$+#1$}}
\newcommand{\loss}[1]{\textcolor{negred}{$-#1$}}

\newtcolorbox{takeaway}[1]{
 colback=black!4, colframe=black!55, boxrule=0.6pt,
 left=6pt, right=6pt, top=4pt, bottom=4pt,
 title={\textbf{#1}}, fonttitle=\normalsize, coltitle=black,
 titlerule=0pt, colbacktitle=black!4}

\usepackage{colortbl}   
\definecolor{surgtint}{HTML}{EEF4EC}
\newcommand{\best}[1]{\textbf{#1}}

\newcommand{\rev}[1]{#1}
\newcommand{\detband}{2.3}                
\newcommand{\segband}{1.5}                
\newcommand{\inband}{$^{\circ}$}          

\title{Should You Train Your Surgical VFM? An Empirical Study of Freezing, Finetuning, and In-Domain Pretraining}

\author{\name John J. Han \email john.j.han@vanderbilt.edu \\ \addr Vanderbilt University
      \AND
      \name Adam Schmidt 
      \\ \addr Intuitive Surgical Inc. 
      \AND 
      \name Muhammad Abdullah Jamal 
      \\ \addr Intuitive Surgical Inc. 
      \AND 
      \name Chinedu Nwoye 
      \\ \addr Intuitive Surgical Inc.
      \AND
      \name Anita Rau 
      \\ \addr Intuitive Surgical Inc.
      \AND
      \name Jie Ying Wu 
      \\ \addr Vanderbilt University 
      \AND 
      \name Omid Mohareri 
      \\ \addr Intuitive Surgical Inc.
}

\def\month{MM}  
\def\year{YYYY} 
\def\openreview{\url{https://openreview.net/forum?id=11199}} 

\begin{document}

\maketitle

\begin{abstract}
Practitioners applying vision foundation models (VFMs) to surgical tasks face a growing set of design choices they rarely have the compute to validate: which pretraining recipe to use, whether to freeze the backbone or finetune end-to-end, and whether to train from scratch or adapt an off-the-shelf checkpoint. We present a controlled evaluation of eight vision foundation model backbones, both publicly available and pretrained by us on surgical data, across six benchmarks spanning detection, pose estimation, and segmentation, under both frozen-backbone and end-to-end finetuning regimes. Rather than crowning a single best backbone, we ask how a backbone should be used, and we find that how good a backbone's frozen features already are for the task is a useful guide to how aggressively it should be adapted. \rev{On both segmentation benchmarks, the backbones with the strongest linear-probe scores are those for which freezing wins.} Given an adequate decoder, freezing beats \rev{our finetuning recipe} by \rev{$3.4$ to $13.4$ mIoU for the four strongest backbones}, a result that standard linear-probe evaluations miss because they conflate decoder capacity with backbone adaptation. In-domain pretraining helps largely in the frozen regime, where it is worth roughly $4\times$ the downstream labels\rev{\ for our matched MAE pair}. We further show that continued pretraining on \rev{a $100$k-image in-domain subset recovers most of the benefit} of pretraining a surgical VFM from scratch, \rev{but only on the target surgery those images resemble}. Code and models will be made available.
\end{abstract}

\section{Introduction}\label{sec:intro}

In recent years, artificial intelligence (AI) has become a driving force in computer-assisted surgical interventions. Data-driven methods have shown remarkable success in computer vision tasks such as surgical scene segmentation~\citep{endovis18}, action recognition~\citep{bian2024algorithms}, object detection~\citep{cholectrack20}, and tissue tracking~\citep{schmidt2024tracking}. In the context of robot-assisted minimally invasive surgery (RAMIS), visual and spatial intelligence can enable downstream capabilities such as 3D reconstruction~\citep{wang2022neural,xu2024review,schmidt2024tracking}, language interfaces~\citep{perez2025surglavi,honarmand2024vidlpro}, and autonomy~\citep{da2021automating,kim2024surgical,kim2025srt,acar2025monocular}. Consequently, developing models with robust visual representations that capture both the semantic and geometric nature of the surgical scene is a necessary step towards intelligent RAMIS systems.

In the computer vision community, vision foundation models (VFMs) have gained significant traction because of their scalability and generalization capabilities. Through large-scale pre-training, VFMs learn transferable representations that perform well across diverse downstream tasks. Self-supervised learning (SSL) has emerged as the dominant pre-training paradigm because it does not rely on large-scale labeled data, instead learning robust features via a pretext task (e.g., masked autoencoding) or self-distillation. This property is particularly important in surgical computer vision, where large-scale expert annotation is costly and difficult to obtain. Motivated by this challenge, recent efforts have focused on compiling large surgical video datasets for VFM development~\citep{hirsch2023self,wang2023foundation,batic2024endovit,schmidgall2024general,jaspers2025scaling,yang2025large}, producing promising results in global image-level tasks such as phase recognition~\citep{ramesh2023dissecting,hirsch2023self} and triplet recognition~\citep{batic2024endovit,yang2025large}. In practice, practitioners can either use off-the-shelf VFMs or train their own surgical VFM to fine-tune or extract features for their surgical AI applications, thus alleviating the annotation burden.

However, the integration of surgical VFMs is not necessarily straightforward, and many practical design choices arise. When is it better to use an off-the-shelf VFM trained on natural images (e.g., MAE~\citep{he2022masked} trained on ImageNet-1k~\citep{deng2009imagenet}) than to train one's own surgical VFM? In low-resource settings, is extracting features from a frozen backbone better than end-to-end fine-tuning? When fine-tuning end-to-end, what is the best training strategy? These questions are crucial when adopting a VFM for surgical AI, yet most practitioners lack the compute budget to investigate these axes themselves.

A further subtlety is how surgical VFMs are usually compared. Backbones are typically evaluated in two settings: frozen with a lightweight linear probe, and end-to-end with a high-capacity task decoder. Comparing across these settings mixes the quality of the pre-trained features with the capacity of the decoder, so a frozen backbone is rarely given a decoder as expressive as the one finetuning enjoys. When we pair a frozen backbone with the same high-capacity decoder, freezing \rev{exceeds our end-to-end fine-tuning recipe} for the strongest backbones in our study, by as much as $13.4$ mIoU on segmentation.

In this work, we conduct a large-scale empirical study of VFMs for surgical AI, using popular off-the-shelf models trained on natural images alongside surgical VFMs that we train ourselves on the publicly available LEMON~\citep{che2026lemon} dataset. Our contributions are:

\begin{enumerate}
    \item \textbf{A cheap, testable \rev{signal} for freezing vs. finetuning.} We define frozen-feature quality as linear-probe performance, show that it tracks the benefit of freezing\rev{\ on our segmentation benchmarks, and evaluate a simple threshold rule, reporting both where it succeeds and where it does no better than always freezing.}
    \item \textbf{Practical \rev{observations} for the low-resource regime.} We quantify the value of in-domain pre-training under limited labels, show that continued pre-training on \rev{a $100$k-image subset of} unlabeled surgical images recovers most of the benefit of pre-training from scratch \rev{on the target it resembles}, and find that starting from a public checkpoint outweighs the choice of pre-training corpus at a fixed compute budget.
    \item \textbf{Frozen backbones can beat finetuning given a capable decoder.} We show that, evaluated with the same high-capacity decoder, a frozen backbone outperforms \rev{our} end-to-end fine-tuning \rev{recipe} for the strongest backbones, making freezing the cheaper and\rev{, in these cases, better-performing} choice.
    \item \textbf{Open models and code.} We release our surgically pre-trained backbones and full evaluation code to support reproducible VFM development in surgery.
\end{enumerate}

We organize our findings into distinct takeaways, of which we highlight four. First, in-domain pre-training is overwhelmingly a \emph{frozen-regime} advantage: it yields large gains when the backbone is fixed, but these gains largely wash out under end-to-end fine-tuning. Second, its value \rev{depends on the starting point}: given a matched decoder, surgical pre-training is worth $+9.2$ mIoU to MAE but only $+2.6$ to DINOv2, \rev{whose natural-image features already transfer well to the surgical domain}. Third, whether to freeze or fine-tune \rev{tracks} frozen feature quality; we therefore \rev{suggest} that practitioners measure frozen performance \emph{first}\rev{, before deciding} whether to fine-tune at all. Fourth, for practitioners without a large in-domain corpus, continued pre-training of an off-the-shelf model on \rev{a $100$k-image subset of} unlabeled surgical images recovers most of the benefit of pre-training a surgical VFM from scratch\rev{\ on the target procedure those images resemble}.

Taken together, our experiments suggest that incorporating VFMs into surgical AI is not straightforward and requires careful implementation, but also that \rev{cheap measurements, such as a frozen linear probe, carry useful signal about which choices are likely to pay off. Because most of our results come from single runs, we report run-to-run bands and treat smaller differences as ties.} We will release our code and model weights.
\section{Related Work}
\label{sec:related}

\paragraph{Surgical foundation models via dataset curation.}
The dominant thread in surgical VFM research pairs the assembly of a
large unlabeled corpus with self-supervised pretraining of one backbone.
\citet{wang2023endofm} curate over 33{,}000 endoscopic video clips and
pretrain a video transformer with a self-distillation objective, while~\citet{batic2024endovit} compile Endo700k, a collection of roughly 700{,}000
images drawn from nine minimally-invasive-surgery datasets, and pretrain a
Vision Transformer using masked autoencoding. 
Most recently,~\citet{jaspers2025surgenet} assemble the largest reported surgical corpus,
comprising several million frames spanning multiple procedures, and use
DINO-style pretraining; notably, they report that procedure-diverse
pretraining outperforms procedure-specific pretraining and that in-domain
pretraining benefits are largest in the frozen-encoder regime. Across these
efforts the pattern is consistent: a new corpus is introduced, a single
pretraining recipe is applied, and the resulting model is shown to improve
over ImageNet initialization on a handful of downstream tasks. In contrast, we
introduce neither a new corpus nor a new backbone; we take existing
natural-image and surgical backbones as given and study how they should be
adapted and evaluated, an axis these data curation-focused works do not isolate.

\paragraph{Surgical pretraining recipes.}
A smaller body of work treats the pretraining \emph{method}, rather than the
data, as the primary contribution. \citet{ramesh2023dissecting} conduct a
systematic study of contrastive and distillation-based SSL methods adapted to
the surgical domain, analyzing the effect of pretraining hyperparameters and
of the amount of labeled and unlabeled data on downstream phase and tool
recognition. \citet{chen2025endomamba} introduce a hierarchical
self-supervised pretraining scheme built on a state-space backbone, targeting
efficient real-time video understanding. These studies establish that the
choice of objective and pretraining configuration materially affects surgical
representation quality. Whereas they vary the pretraining recipe and hold the
downstream evaluation fixed, we hold the backbones fixed and vary the
downstream regime---frozen versus finetuned, decoder capacity, learning-rate
strategy, and label budget---and show that these usage choices, and the
evaluation protocol itself, can reorder which backbone appears best.

\paragraph{Transfer learning beyond surgery.}
Whether to freeze or finetune, and whether in-domain pretraining helps, has
been studied for years outside surgery, but the answers conflict.
\citet{kornblith2019better} show that ImageNet features transfer unevenly and
barely help on fine-grained tasks, and \citet{raghu2019transfusion} find that
ImageNet pretraining adds little over training small models from scratch on
radiographs. In-domain pretraining is no safer a bet: \citet{mei2022radimagenet}
report that a medical corpus beats ImageNet, yet \citet{juodelyte2023revisiting} finds the
opposite and concludes the source domain matters less than
expected. Two things distinguish our work. Most use CNNs and supervised ImageNet weights on classification,
whereas we study self-supervised Vision Transformers on detection, pose, and
segmentation. More importantly, this work asks which backbone to start
from, while we take the backbone as given and ask how to use it.

\section{Experimental Setup}
\label{sec:methods}

\subsection{Data}
\label{sec:data}

\paragraph{Surgical pretraining corpus.}
For in-domain pretraining we use LEMON~\citep{che2026lemon}, a large-scale surgical dataset of approximately $3.4$ million frames curated from 35 procedures spanning laparoscopic and robotic surgeries. We opt to use the LEMON dataset due to its high quality curation pipeline. Frames are sampled at 1\,fps. \rev{Throughout, one \emph{epoch} denotes one pass over the pretraining corpus (on LEMON, a fixed ${\approx}3.2$M images, e.g.\ $781$ iterations at batch size $4096$, slightly fewer than its $3.4$M frames; for LeJEPA, see Table~\ref{tab:models}), so equal epoch counts on corpora of different sizes correspond to different numbers of gradient steps (Table~\ref{tab:models} reports both).} We refer to models pretrained on this corpus as the ``(LEMON)'' variants throughout. Unless otherwise noted, LEMON images are normalized with dataset-specific statistics rather than ImageNet statistics. 

\paragraph{Downstream benchmarks.}
We evaluate on six public surgical benchmarks spanning three task families:
object detection on CholecTrack20~\citep{cholectrack20} and
m2cai16-tool-locations~\citep{m2cai16}; pose estimation on
SurgPose~\citep{wu2025surgpose} and PhaKIR~\citep{phakir}; and semantic
segmentation on CholecInstanceSeg~\citep{alabi2025cholecinstanceseg} and
SAR-RARP50~\citep{psychogyios2023sar}. Detection and pose are reported as mean
average precision (mAP); segmentation as mean intersection-over-union (mIoU).
These benchmarks span two of the most common procedures: CholecTrack20,
m2cai16, and CholecInstanceSeg are laparoscopic cholecystectomy, while
SAR-RARP50 is robot-assisted radical prostatectomy. This lets us probe how
the match between pretraining and target distributions affects transfer.
Per-dataset statistics (image counts and class counts)
are given in Appendix~\ref{app:dataset-details}. \rev{Unless otherwise specified, we use the official splits for every dataset.}

\rev{\paragraph{PhaKIR protocol.} PhaKIR's official test set is not publicly available, so we hold out training Video~13 as our test set. Video~13 is excluded from every label fraction and from all frozen probes. PhaKIR has no validation split in our protocol; we report the final checkpoint of each run and perform no model selection or hyperparameter tuning on Video~13.}

\rev{\paragraph{Overlap between pretraining and evaluation data.} The LEMON dataset is curated from publicly available surgical videos on YouTube. Because three of our benchmarks (CholecTrack20, m2cai16, CholecInstanceSeg) are cholecystectomy datasets, we checked all six test splits for overlap with LEMON. We searched each test frame's nearest LEMON frames with a copy-detection descriptor and tested whether any test video's matches line up in time with a single LEMON video, as shared footage would. We find no evidence of video-level overlap for any benchmark (details in Appendix~\ref{app:overlap})}.

\subsection{Models}
\label{sec:models}

We compare eight pretrained backbones that vary along three axes: the
pretraining \emph{objective} (self-distillation vs.\ masked reconstruction vs.\
predictive), the pretraining \emph{corpus} (web-scale natural images vs.\
in-domain surgical data), and the \emph{architecture}. Except where noted, all
backbones are ViT-B~\citep{visiontransformer} at patch size $16$. Two exceptions are
called out explicitly because they preclude a strictly controlled comparison:
DINOv2\,(LVD) is ViT-B at patch size $14$ (its released checkpoint), and LEMON-FM is a ConvNeXt-L~\citep{liu2022convnet}
($\sim$198M parameters vs.\ $\sim$86M for ViT-B). Table~\ref{tab:models} summarizes the backbones.

\begin{table}[t]
\centering
\caption{The eight evaluated backbones. ``Corpus'' indicates the pretraining
data (LVD / IN-1k are natural images; LEMON is in-domain surgical). Backbones
are ViT-B/16 unless noted. \rev{For backbones we pretrain, we report the number of epochs (passes over the corpus as defined in Sec.~\ref{sec:data}, except for LeJEPA$^\ddagger$), the resulting number of gradient steps, the batch size, and the GPUs used; ``off-the-shelf'' denotes a publicly released checkpoint whose pretraining compute is far larger than ours. Because epochs are defined per corpus, the MAE (IN-1k) and MAE (LEMON) pair shares a schedule but not a step budget.}}
\label{tab:models}
\small
\resizebox{\textwidth}{!}{%
\begin{tabular}{l l l l c r c l}
\toprule
Backbone & Objective & Corpus (images) & Arch. & \rev{Epochs} & \rev{Steps} & \rev{Batch} & \rev{GPUs} \\
\midrule
DINOv2 (LVD)    & Self-distillation      & LVD-142M (142M)   & ViT-B/14 & \multicolumn{4}{c}{off-the-shelf (distilled from ViT-g)} \\
DINOv3 (LVD)    & Self-distillation      & LVD-1689M (1.7B)  & ViT-B/16 & \multicolumn{4}{c}{off-the-shelf} \\
MAE (IN-1k)     & Masked reconstruction  & ImageNet-1k (1.28M) & ViT-B/16 & 400 & \rev{${\approx}125$k} & 4096 & 2$\times$H200 \\
LeJEPA (IN-1k)  & Predictive (JEPA)      & ImageNet-1k (1.28M) & ViT-B/16 & 100$^\ddagger$ & \rev{$78.1$k} & 256 & 1$\times$H200 \\
DINOv2 (LEMON)  & Self-distillation      & LEMON (3.4M)      & ViT-B/16 & \rev{${\approx}200$} & \rev{625k} & 1024 & 8$\times$H200 \\
MAE (LEMON)     & Masked reconstruction  & LEMON (3.4M)      & ViT-B/16 & 400 & \rev{${\approx}312$k} & 4096 & 2$\times$H200 \\
LeJEPA (LEMON)  & Predictive (JEPA)      & LEMON (3.4M)      & ViT-B/16 & 100$^\ddagger$ & \rev{$78.1$k} & 256 & 1$\times$H200 \\
LEMON-FM$^\dagger$ & Self-distillation   & LEMON             & ConvNeXt-L & \multicolumn{4}{c}{off-the-shelf} \\
\bottomrule
\end{tabular}}
\\[2pt]
{\footnotesize $^\dagger$ Uncontrolled reference point: different architecture
and parameter count from the ViT-B backbones. \rev{$^\ddagger$ For LeJEPA, an epoch is a fixed $781$ iterations (${\approx}200$k images) on every corpus, so all LeJEPA runs are step-matched (App.~\ref{app:lejepa-impl}).}}
\end{table}

\paragraph{Backbones we pretrain.}
The natural-image DINO backbones (DINOv2 ~\citep{oquab2023dinov2}, DINOv3~\citep{simeoni2025dinov3}) use publicly released checkpoints. The surgical variants (DINOv2/LEMON, MAE/LEMON, LeJEPA/LEMON) and the natural-image LeJEPA/IN-1k~\citep{balestriero2025lejepa} and MAE/IN-1k~\citep{he2022masked} are pretrained by us on the respective corpora; pretraining hyperparameters are reported in Table~\ref{tab:models} and Appendix~\ref{app:impl-details}. We attempt to pre-train these models as close to the original implementations as possible. As a result, we choose baseline training budgets for every model: LeJEPA for 100 epochs, MAE for 400 epochs, and DINOv2 for 625k iterations. \rev{These budgets differ substantially across backbones (Table~\ref{tab:models}). LeJEPA in particular is pretrained with far less compute than MAE and DINOv2, so its absolute standing understates the method. Within the MAE pair, MAE (LEMON) receives roughly $2.5\times$ more gradient steps than MAE (IN-1k) because LEMON is larger. Across objectives, the pretraining corpus, data scale, and compute all differ. We therefore do not interpret differences between objectives, or between our checkpoints and the off-the-shelf ones, as causal effects of the pretraining objective.} 

\subsection{Evaluation protocols and Implementation Details}
\label{sec:protocols}

Because our central claim concerns how backbones are \emph{used}, we define the
evaluation protocols precisely; the results reference them by name.

\paragraph{Frozen vs.\ end-to-end.}
Each backbone is evaluated in two adaptation regimes. In the \emph{frozen} regime, the backbone weights are fixed and only a task head is trained; in the \emph{end-to-end} regime, the backbone and head are trained jointly. Furthermore, we compare the performance of off-the-shelf models and in-domain surgical VFMs on surgical downstream datasets. 

\paragraph{Decoder capacity.}
The frozen and end-to-end regimes are conventionally paired with different
task heads, which confounds decoder capacity with backbone adaptation. To
separate the two, for segmentation we evaluate three protocols rather than two:
\emph{frozen$+$linear} (a frozen backbone with a single linear layer, i.e.\ a
linear probe of dense features), \emph{frozen$+$DPT} (a frozen backbone with a
high-capacity DPT decoder~\citep{dpt}), and \emph{end-to-end$+$DPT} (the
backbone finetuned with the same DPT decoder). Contrasting frozen$+$linear with
frozen$+$DPT isolates decoder capacity; contrasting frozen$+$DPT with
end-to-end$+$DPT isolates backbone adaptation. For object detection, we use the Mask R-CNN head~\cite{he2017mask}, which is the standard head for this task. Finally, we use ViTPose~\cite{xu2022vitpose} for pose estimation.

\paragraph{Data efficiency.}
To quantify the value of pretraining in data efficiency, we train task heads (frozen regime) and full models (end-to-end regime) on $25\%$, $50\%$, $75\%$, and $100\%$ of the downstream training labels. In these experiments, we keep the \rev{evaluation splits} fixed at $100\%$ for fair comparisons. We randomly sample N\% from the labeled dataset with a fixed seed to perform these experiments\rev{; for PhaKIR, fractions are sampled at the video level.} 

\paragraph{Learning-rate strategy.}
For end-to-end finetuning we compare three optimizer configurations: a constant learning rate across backbone and head; a split rate ($10^{-6}$ backbone, $10^{-4}$ head); and layer-wise learning-rate decay. Across these experiments, we set the optimizer as AdamW~\cite{adamw} and train for 100 epochs. We do not add any data augmentations. 

\paragraph{Continued pretraining.}
To study low-resource domain adaptation, we continue pretraining an off-the-shelf MAE\,(IN-1k, 1.6k epochs) on surgical data at a low constant learning rate ($10^{-6}$, no schedule, linear-scaled with batch size), comparing the full LEMON corpus against a randomly sampled $100$k-image LEMON subset. Adapted checkpoints are evaluated by linear probing on the segmentation benchmarks. 

\paragraph{Implementation.}
We use the released codebases to perform all pre-training experiments and simply swap out the data loading code with our datasets. For segmentation and pose estimation, we use the mmsegmentation~\cite{mmseg} and mmpose~\cite{mmpose} libraries to load in the backbones and train for the specific downstream task. Additional details are provided in App.~\ref{app:impl-details}. 

For all pre-training experiments, we use H200 GPUs. For all finetuning experiments, we use A100 40GB GPUs. We will release our code and models.

\rev{\paragraph{Run-to-run variation.} Most results in this paper come from a single run per configuration. To gauge run-to-run variation, we compare repeated runs of the same configuration. For pose estimation and segmentation, we repeated a subset of configurations twice; the largest difference between repeats was $\segband$ points (the individual repeat values were not retained). For detection, sixteen CholecTrack20 and m2cai16 configurations were re-run as part of the data-efficiency and corpus experiments; the largest difference between runs of the same configuration was $\detband$ mAP. Tables report the first run throughout. We use these maxima as indicative bands, not confidence intervals: a difference smaller than the band (marked \inband\ in tables where relevant) is treated as a tie.}
\section{Results and Discussion}
\label{sec:results}

This section proceeds as follows. Sec.~\ref{sec:main-benchmark} reports the main benchmark and sets the landscape of the study. Sec.~\ref{sec:head-capacity} adds a head-capacity ablation that reinterprets it. Sec.~\ref{sec:data-eff-frozen} shows that frozen backbones are the label-efficient choice. Secs.~\ref{sec:corpus} and \ref{sec:continued} then present two ways to acquire good surgical features: choosing the pretraining-corpus composition and \rev{data-efficient} continued pretraining. Sec.~\ref{sec:distance} asks whether visual similarity can predict these outcomes in advance, without spending the compute. Sec.~\ref{sec:lr} closes with the learning-rate strategy for end-to-end finetuning, and Sec.~\ref{sec:synthesis} synthesizes everything\rev{. Throughout, we treat differences smaller than the run-to-run bands of Sec.~\ref{sec:protocols} ($\pm\detband$ mAP for detection, $\pm\segband$ for pose and segmentation) as ties.}

\subsection{The landscape: backbones $\times$ tasks $\times$ regime}
\label{sec:main-benchmark}

\begin{figure}[t]
\centering
\includegraphics[width=\textwidth]{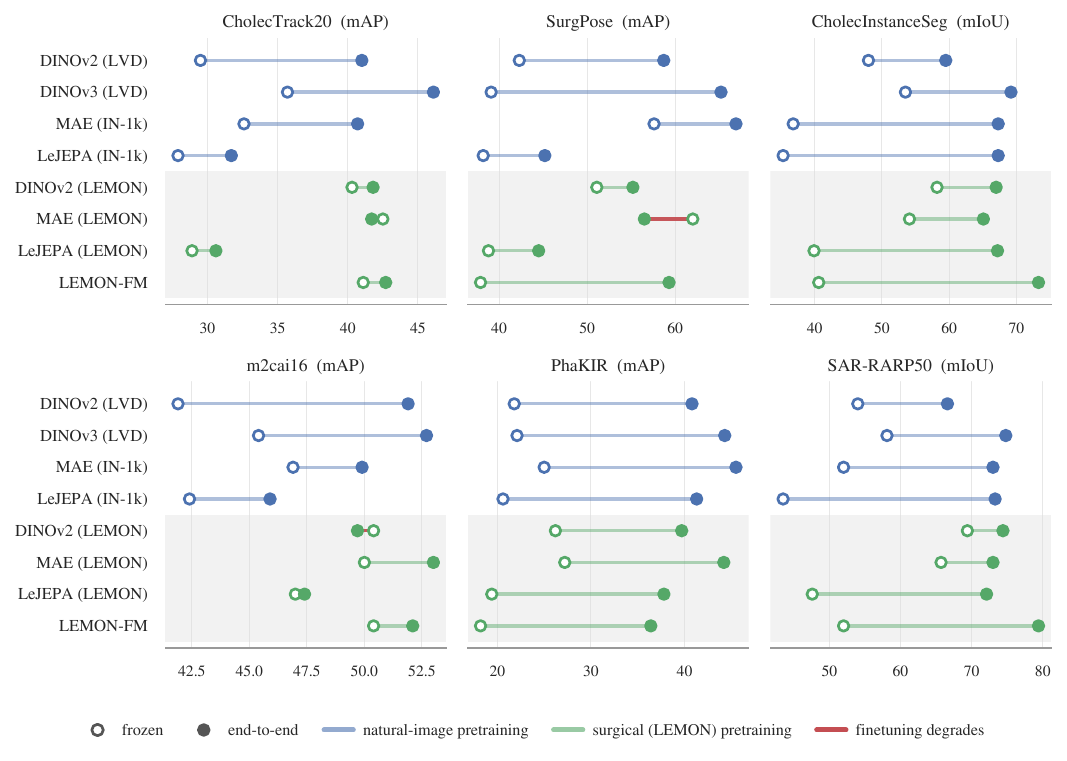}
\caption{Frozen backbone (hollow marker) versus end-to-end finetuned (filled marker) performance for each backbone. Color denotes pretraining corpus; red segments mark the cases where finetuning degrades performance relative to freezing\rev{; several of these are within the run-to-run bands of Sec.~\ref{sec:protocols}}. Panels are grouped by task family. LEMON-FM is a ConvNeXt-L and is included as an uncontrolled reference point.}
\label{fig:main}
\end{figure}

We evaluate eight pretrained backbones on six surgical benchmarks under two regimes: a frozen backbone with a task-specific head, and end-to-end finetuning. The benchmarks span object detection (CholecTrack20, m2cai16; mAP), pose estimation (SurgPose, PhaKIR; mAP), and segmentation (CholecInstanceSeg, SAR-RARP50; mIoU). The backbones vary along two axes: the pretraining objective (DINOv2/v3 self-distillation, MAE masked image reconstruction, and LeJEPA joint-embedding prediction) and the pretraining corpus (web-scale natural images, LVD; ImageNet-1k; and the in-domain surgical corpus, LEMON). Table~\ref{tab:main} reports all results, and Fig.~\ref{fig:main} visualizes the frozen$\rightarrow$finetuned transition per backbone.

Three backbones require caveats before we interpret the table. First, all MAE\,(IN-1k) results in Table~\ref{tab:main} use a checkpoint we pretrained ourselves for $400$ epochs for fair comparison. This matches the \rev{epoch count} of MAE\,(LEMON)\rev{, though because a LEMON epoch contains $2.5\times$ more images, MAE\,(LEMON) receives roughly $2.5\times$ more gradient steps (Table~\ref{tab:models}); the pair shares objective, architecture, and schedule, but not compute}. It differs from the publicly released $1600$-epoch MAE checkpoint, which we instead use as the starting point for continued pretraining in Sec.~\ref{sec:continued}. The difference between the two checkpoints is itself informative. Under an identical linear probe on CholecInstanceSeg, the $400$-epoch model reaches $36.8$ mIoU while the $1600$-epoch model reaches $43.0$. Within a fixed method, corpus, and architecture, a $4\times$ increase in pretraining budget is therefore worth roughly $+6$ mIoU of frozen feature quality. We return to this when interpreting LeJEPA, whose pretraining budget is substantially smaller than that of the other backbones.

Second, both LeJEPA\,(IN-1k) and LeJEPA\,(LEMON) were trained for $100$ epochs on a single H200 GPU. Our MAE models were trained for $400$ epochs on two H200s, and DINOv2 on eight H200s. We chose the LeJEPA budget deliberately, since the original LeJEPA work also used $100$ epochs in its baseline experiments, and LeJEPA plateaus after roughly $75$ epochs (Appendix~\ref{app:lejepa}). Still, cross-backbone comparisons that involve LeJEPA are not objective-level comparisons of the pretraining methods.

Third, LEMON-FM is a special case. It is a ConvNeXt-L ($\sim$198M parameters) trained with the original DINO recipe, whereas every other backbone is a ViT-B ($\sim$86M). Architecture and capacity therefore confound its rankings, so we treat LEMON-FM as an uncontrolled reference point rather than a direct, apples-to-apples comparison.

\begin{table}[t]
\centering
\caption{Main benchmark. \textbf{F} denotes a frozen backbone with a task-specific head, \textbf{E2E} denotes end-to-end finetuning (mAP for detection and pose; mIoU for segmentation). \textbf{Bold} marks the best backbone per column among the controlled ViT-B models; the best F and E2E are bolded separately. Surgically pretrained backbones are shaded. Frozen segmentation uses a linear probe; frozen detection and pose use task heads of standard capacity (see Sec.~\ref{sec:main-benchmark}).}
\label{tab:main}
\resizebox{\textwidth}{!}{%
\begin{tabular}{l cc cc cc cc cc cc}
\toprule
& \multicolumn{4}{c}{\textbf{Detection (mAP)}}
& \multicolumn{4}{c}{\textbf{Pose (mAP)}}
& \multicolumn{4}{c}{\textbf{Segmentation (mIoU)}} \\
\cmidrule(lr){2-5}\cmidrule(lr){6-9}\cmidrule(lr){10-13}
& \multicolumn{2}{c}{CholecTrack20} & \multicolumn{2}{c}{m2cai16}
& \multicolumn{2}{c}{SurgPose} & \multicolumn{2}{c}{PhaKIR}
& \multicolumn{2}{c}{CholecInstSeg} & \multicolumn{2}{c}{SAR-RARP50} \\
\cmidrule(lr){2-3}\cmidrule(lr){4-5}\cmidrule(lr){6-7}
\cmidrule(lr){8-9}\cmidrule(lr){10-11}\cmidrule(lr){12-13}
\textbf{Backbone} & F & E2E & F & E2E & F & E2E & F & E2E & F & E2E & F & E2E \\
\midrule
\multicolumn{13}{l}{\emph{Natural-image pretraining}}\\
DINOv2 (LVD)    & 29.5 & 41.0 & 41.9 & 51.9 & 42.3 & 58.7 & 21.8 & 40.8 & 48.0 & 59.5 & 54.0 & 66.6 \\
DINOv3 (LVD)    & 35.7 & \best{46.1} & 45.4 & 52.7 & 39.1 & 65.2 & 22.1 & 44.3 & 53.5 & \best{69.2} & 58.1 & \best{74.8} \\
MAE (IN-1k)     & 32.6 & 40.7 & 46.9 & 49.9 & 57.6 & \best{66.9} & 25.0 & \best{45.5} & 36.8 & 67.3 & 52.0 & 73.0 \\
LeJEPA (IN-1k)  & 27.9 & 31.7 & 42.4 & 45.9 & 38.2 & 45.2 & 20.6 & 41.3 & 35.3 & 67.3 & 43.5 & 73.3 \\
\midrule
\rowcolor{surgtint} \multicolumn{13}{l}{\emph{Surgical (LEMON) pretraining}}\\
\rowcolor{surgtint} DINOv2 (LEMON)  & 40.3 & 41.8 & \best{50.4} & 49.7 & 51.1 & 55.2 & 26.2 & 39.7 & \best{58.2} & 67.0 & \best{69.4} & 74.4 \\
\rowcolor{surgtint} MAE (LEMON)     & \best{42.5} & 41.7 & 50.0 & \best{53.0} & \best{62.0} & 56.5 & \best{27.2} & 44.2 & 54.1 & 65.1 & 65.7 & 73.0 \\
\rowcolor{surgtint} LeJEPA (LEMON)  & 28.9 & 30.6 & 47.0 & 47.4 & 38.8 & 44.5 & 19.4 & 37.8 & 39.9 & 67.2 & 47.6 & 72.1 \\
\rowcolor{surgtint} LEMON-FM$^\dagger$ & 41.1 & 42.7 & 50.4 & 52.1 & 37.9 & 59.3 & 18.2 & 36.4 & 40.6 & 73.3 & 52.0 & 79.4 \\
\bottomrule
\end{tabular}}
\\[2pt]
{\footnotesize $^\dagger$ ConvNeXt-L (others ViT-B); uncontrolled reference point, excluded from bolding, see Sec.~\ref{sec:main-benchmark}.}
\end{table}

\begin{takeaway}{Takeaway 1: In-domain pretraining is a frozen-regime advantage that finetuning \rev{largely} erases.}
\rev{For both matched pairs}, surgical (LEMON) pretraining substantially improves frozen performance. However, that advantage largely vanishes after end-to-end finetuning.
\end{takeaway}

Comparing DINOv2\,(LVD) to DINOv2\,(LEMON) and MAE\,(IN-1k) to MAE\,(LEMON), the frozen advantage of surgical pretraining ranges from roughly $+2$ to $+17$ points and holds on all six benchmarks. In-domain pretraining is therefore especially valuable when the backbone stays frozen. Under end-to-end finetuning, these gaps collapse to within a few points. In several cases the natural-image model even matches or overtakes its surgical counterpart. MAE\,(LEMON) is $\sim\!10$ points worse than MAE\,(IN-1k) on finetuned SurgPose ($56.5$ vs $66.9$). Likewise, DINOv2\,(LEMON)'s frozen lead on CholecTrack20 ($40.3$ vs $29.5$) disappears once both are finetuned ($41.8$ vs $41.0$). \rev{One likely reason} is that finetuning lets the backbone adapt to the target domain using the downstream labels themselves, so a natural-image checkpoint is a strong initialization even for an out-of-domain dataset. Generalist models such as DINOv2\,(LVD) were also trained with far more compute and data, which strengthens that initialization further. \rev{For the same reason, neither pair is perfectly matched: DINOv2\,(LVD) also differs in patch size and was distilled from a ViT-g, and MAE\,(LEMON) receives more gradient steps than MAE\,(IN-1k). The direction of the effect is consistent across both pairs, but its size should not be attributed to the corpus alone.} Sec.~\ref{sec:data-eff-frozen} gives a further advantage of frozen backbones: label efficiency.

\begin{takeaway}{Takeaway 2: The benefit of surgical in-domain pretraining \rev{depends on the starting point}.}
Under a high-capacity decoder, surgical pretraining is worth $+9.2$ mIoU to MAE but only $+2.6$ to DINOv2: \rev{the natural-image DINOv2 features already transfer well to surgery, leaving less room for in-domain data to help.}
\end{takeaway}

\noindent
On CholecInstanceSeg, with a frozen backbone and a DPT decoder, MAE improves from $66.3$ (IN-1k) to $75.5$ (LEMON). DINOv2 improves only from $72.9$ (LVD) to $75.5$ (LEMON): it reaches the same endpoint from a higher starting point. Both objectives yield usable dense features from natural images when paired with an adequate decoder. However, \rev{DINOv2\,(LVD)} starts closer to the surgical ceiling and gains little from in-domain data, whereas \rev{MAE\,(IN-1k)} has more room to improve. \rev{We cannot attribute this to the objective alone: DINOv2\,(LVD) was trained on roughly $100\times$ more images than MAE\,(IN-1k) and distilled from a larger model, so data scale and recipe are confounded with the objective here.} In short, whether in-domain pretraining helps depends on the model, and the effect is smaller than a linear probe alone would suggest.

\subsection{Disentangling decoder capacity from backbone adaptation}
\label{sec:head-capacity}

The frozen protocol of Table~\ref{tab:main} pairs the backbone with a linear segmentation head, whereas end-to-end finetuning uses a DPT decoder. The frozen$\rightarrow$finetuned gap therefore conflates two factors: greater decoder capacity and backbone adaptation. To separate them, we add a third protocol on both segmentation benchmarks: a frozen backbone with a DPT decoder (Table~\ref{tab:dpt}).

\begin{table}[t]
\centering
\caption{Decoder capacity versus backbone adaptation on both segmentation benchmarks (mIoU). ``Frozen$+$DPT'' isolates decoder capacity by holding the backbone fixed. $\Delta$ is frozen$+$DPT minus end-to-end: \textcolor{posgreen}{positive} means freezing the backbone \emph{outperforms} finetuning it, given an adequate decoder, and \textcolor{negred}{negative} means finetuning wins. Backbones are ordered by CholecInstanceSeg frozen$+$linear score; LEMON-FM (ConvNeXt-L) is set apart as an uncontrolled reference point. \rev{\inband: within the $\pm\segband$ run-to-run band, treated as a tie (not bolded).}}
\label{tab:dpt}
\small
\begin{tabular}{l ccc@{\hskip 6pt}r c ccc@{\hskip 6pt}r}
\toprule
& \multicolumn{4}{c}{\textbf{CholecInstanceSeg}} & &
  \multicolumn{4}{c}{\textbf{SAR-RARP50}} \\
\cmidrule(lr){2-5}\cmidrule(lr){7-10}
\textbf{Backbone} & F$+$lin & \textbf{F$+$DPT} & E2E & $\Delta$ & &
                    F$+$lin & \textbf{F$+$DPT} & E2E & $\Delta$ \\
\midrule
DINOv2 (LEMON)  & 58.2 & \textbf{75.5} & 67.0 & \gain{8.5} & & 69.4 & \textbf{78.9} & 74.4 & \gain{4.5} \\
MAE (LEMON)     & 54.1 & \textbf{75.5} & 65.1 & \gain{10.4} & & 65.7 & \textbf{77.6} & 73.0 & \gain{4.6} \\
DINOv3 (LVD)    & 53.5 & \textbf{74.3} & 69.2 & \gain{5.1} & & 58.1 & \textbf{78.2} & 74.8 & \gain{3.4} \\
DINOv2 (LVD)    & 48.0 & \textbf{72.9} & 59.5 & \gain{13.4} & & 54.0 & \textbf{76.2} & 66.6 & \gain{9.6} \\
LeJEPA (LEMON)  & 39.9 & 57.6 & \textbf{67.2} & \loss{9.6} & & 47.6 & 73.4 & 72.1 & \gain{1.3}\inband \\
MAE (IN-1k)     & 36.8 & 66.3 & 67.3 & \loss{1.0}\inband & & 52.0 & 74.0 & 73.0 & \gain{1.0}\inband \\
LeJEPA (IN-1k)  & 35.3 & 65.6 & \textbf{67.3} & \loss{1.7} & & 43.5 & 71.5 & \textbf{73.3} & \loss{1.8} \\
\midrule
LEMON-FM$^\dagger$ & 40.6 & 73.3 & 73.3 & $0.0$\inband & & 52.0 & 80.1 & 79.4 & \gain{0.7}\inband \\
\bottomrule
\end{tabular}
\\[2pt]
{\footnotesize $^\dagger$ ConvNeXt-L (others ViT-B); uncontrolled reference point.}
\end{table}

\begin{takeaway}{Takeaway 3: With an adequate decoder,
\emph{freezing beats \rev{our} finetuning \rev{recipe}} for the strongest backbones \rev{on} segmentation.}
Given a DPT decoder, a frozen backbone outperforms \rev{our} end-to-end finetuning \rev{recipe for the four strongest ViT-B backbones on both CholecInstanceSeg and SAR-RARP50, beyond the run-to-run band and} by as much as $13.4$ mIoU.
\end{takeaway}

\noindent
Freezing the backbone and training a DPT head recovers most, and sometimes all, of the gap previously attributed to finetuning. On CholecInstanceSeg, DINOv2\,(LVD) improves by $24.9$ points when moving from a linear to a DPT decoder, which exceeds its end-to-end finetuned performance. The same inversion holds for DINOv3\,(LVD), DINOv2\,(LEMON), and MAE\,(LEMON). SAR-RARP50 shows the same effect: frozen$+$DPT wins for every backbone except LeJEPA\,(IN-1k)\rev{\ (though for MAE\,(IN-1k) and LeJEPA\,(LEMON) by margins within the run-to-run band)}, and the largest margins occur for the strongest backbones ($+9.6$ for DINOv2\,(LVD), $+4.5$ for DINOv2\,(LEMON)).

For these backbones, end-to-end finetuning \rev{with our recipe} is not merely unnecessary; it \rev{underperforms} freezing. This is consistent with a large-capacity model overfitting a comparatively small surgical dataset, whereas a frozen backbone cannot overfit in the same way. \rev{We note, however, that all end-to-end runs share a single recipe (layer-wise decay, $100$ epochs, no data augmentation; App.~\ref{app:impl-details}), and Sec.~\ref{sec:lr} shows that the learning-rate strategy alone can move end-to-end results by up to $7$ mIoU. A more extensively tuned finetuning baseline could therefore narrow these gaps. In particular, the largest gap ($+13.4$, DINOv2\,(LVD)) coincides with that backbone's end-to-end score ($59.5$) being the lowest of any ViT-B backbone.} The practical \rev{implication is that,} for surgical segmentation with a strong pretrained backbone, \rev{freezing the backbone and investing in the decoder is worth trying before finetuning}: this is cheaper to train and, per Sec.~\ref{sec:data-eff-frozen}, far more label-efficient. It also motivates a simple rule of thumb, which we adopt throughout: measure frozen$+$decoder performance before deciding whether to finetune end-to-end.

\begin{takeaway}{Takeaway 4: Under end-to-end finetuning, \rev{a strong generalist matches or outperforms} in-domain pretraining.}
The most consistent finetuned backbone across all six benchmarks (DINOv3) never saw surgical data; however, it is not uniformly best, being outperformed on both pose estimation tasks by MAE\,(IN-1k).
\end{takeaway}

\noindent
Ranking the seven ViT-B backbones per benchmark under end-to-end finetuning, DINOv3\,(LVD) attains a mean rank of $1.50$ and is never worse than second on any task. MAE\,(IN-1k) is second overall (mean rank $2.83$) but wins on both pose estimation tasks ($66.9$ SurgPose, $45.5$ PhaKIR).
DINOv3 also improves over DINOv2\,(LVD) on every matched cell.

Two observations follow. First, in-domain pretraining and \rev{a strong generalist checkpoint} are partially substitutable under finetuning: LEMON pretraining lifts a weak backbone (MAE) into contention, while a strong generalist (DINOv3) reaches the same level with no surgical data at all. \rev{Because DINOv3 differs from our backbones in data ($1.7$B images), compute, and recipe, we cannot say which of these is responsible.} Second, once the backbone is adapted, no single backbone dominates across the board. The best choice is task-dependent, and the spread among the top backbones is modest. We provide further insights in Appendix~\ref{app:freeze-partition}. 

\subsection{Is frozen-feature quality predictive?}
\label{sec:predictive}
 
Sections~\ref{sec:main-benchmark} and~\ref{sec:head-capacity} suggest a pattern: backbones whose frozen features are strong gain little from end-to-end finetuning. In some cases, finetuning these backbones can cause deterioration in performance. Is it possible to empirically determine whether or not to finetune end-to-end from frozen features alone? To study this, we define and evaluate a simple threshold rule using the segmentation results.

We define \emph{frozen-feature quality} as the backbone's linear-probe score on the target task (F$+$lin in Table~\ref{tab:dpt}). We choose the linear probe for a number of reasons. It is the cheapest frozen evaluation a practitioner can run, and it is measured independently of the decoder used to compare regimes. The linear probe also optimizes a convex objective (cross-entropy over a linear map of fixed features, with weight decay), so its score is largely insensitive to optimization choices, unlike the DPT and end-to-end protocols. The decision we wish to predict is the sign of $\Delta$, i.e.\ whether freezing the backbone with a DPT decoder outperforms finetuning it end-to-end with the same decoder. In other words, $\Delta=\text{(frozen+DPT)}-\text{(E2E)}$ from Table~\ref{tab:dpt}.
 
Across the seven ViT-B backbones, the linear-probe score is positively correlated with $\Delta$ on both segmentation benchmarks: Spearman $\rho = 0.64$ on CholecInstanceSeg ($p = 0.12$) and $\rho = 0.71$ on SAR-RARP50 ($p = 0.07$) (Table~\ref{tab:predictive}, Fig.~\ref{fig:predictive}), though neither is significant at $n=7$. We evaluate a simple threshold rule for determining whether or not to finetune end-to-end: \emph{freeze if the linear-probe score is at least $\tau$, otherwise finetune}. We set $\tau$ on one benchmark, as the midpoint between the highest-scoring backbone that prefers finetuning and the lowest-scoring backbone that prefers freezing. On CholecInstanceSeg this gives $\tau_C = 44.0$ mIoU (between $39.9$ and $48.0$), and on SAR-RARP50 $\tau_S = 45.6$ (between $43.5$ and $47.6$). We apply $\tau_C$ to SAR-RARP50 and $\tau_S$ to CholecInstanceSeg. Transferred in either direction, the rule selects the better regime for all seven backbones. Because freezing wins for most backbones, simply always freezing is already correct for $4/7$ backbones on CholecInstanceSeg and $6/7$ on SAR-RARP50, so the rule's gain is concentrated on CholecInstanceSeg, where it identifies all three backbones that should be finetuned. With only one finetuning-preferring backbone on SAR-RARP50, leave-one-out recovers $5/7$\rev{, which is below the always-freeze baseline on that benchmark. Since $\tau$ is set from the same outcomes it is meant to predict, and two of the SAR-RARP50 $\Delta$ values lie within the run-to-run band, we do not consider the threshold a validated decision rule.}

We read this transfer as encouraging but limited. An absolute mIoU threshold depends on benchmark difficulty, and our two benchmarks happen to produce linear-probe scores in a similar range; on an easier benchmark the same boundary could sit far higher. We therefore expect the ordering of backbones by linear-probe score to carry over across tasks more reliably than the value of $\tau$ itself, which a practitioner should calibrate on the target task. \rev{In practice, calibrating $\tau$ requires running both regimes on a few backbones for that task, so we see the threshold mainly as a ranking heuristic: backbones with higher linear-probe scores are the better candidates for freezing.}
 
\begin{table}[t]
\centering
\caption{Frozen-feature quality (linear-probe score) as a predictor of whether to freeze or finetune, on the seven ViT-B backbones of Table~\ref{tab:dpt}. $\rho$: Spearman correlation between the linear-probe score and $\Delta = \text{(frozen}{+}\text{DPT)} - \text{E2E}$. \emph{Transferred}: accuracy of the \rev{post-hoc} rule ``freeze iff linear probe $\geq \tau$'' with $\tau$ set on the \emph{other} benchmark. \emph{Always freeze}: accuracy of the trivial rule. \emph{LOO}: leave-one-backbone-out accuracy, with $\tau$ re-set on the remaining six backbones of the same benchmark.}
\label{tab:predictive}
\small
\begin{tabular}{l c c c c}
\toprule
\textbf{Target benchmark} & $\rho$ ($p$) & Transferred & Always freeze & LOO \\
\midrule
CholecInstanceSeg & $0.64$ ($0.12$) & $7/7$ & $4/7$ & $7/7$ \\
SAR-RARP50        & $0.71$ ($0.07$) & $7/7$ & $6/7$ & $5/7$ \\
\bottomrule
\end{tabular}
\end{table}

\definecolor{predsurg}{HTML}{2B5C8A}
\definecolor{prednat}{HTML}{C0762B}
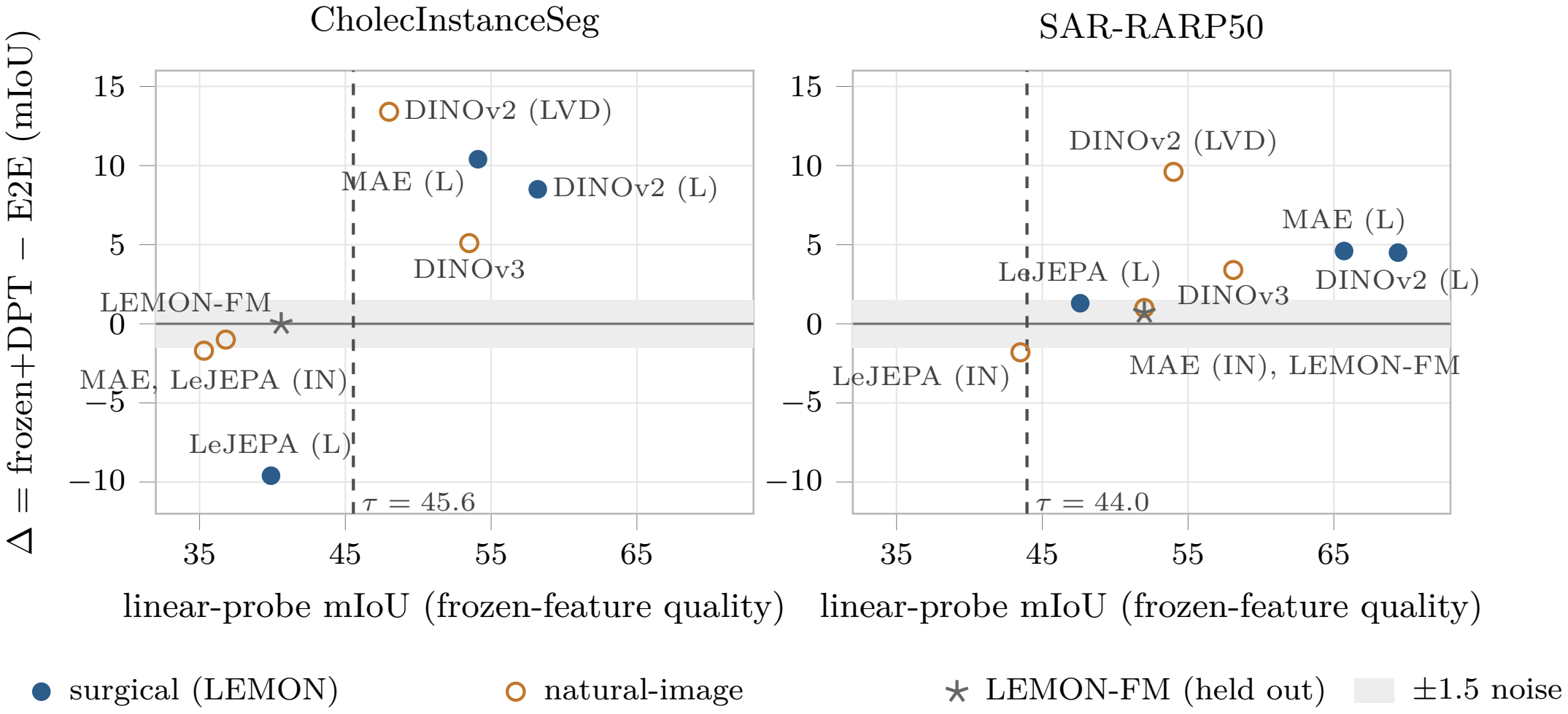
\begin{figure}[t]
\centering
\begin{tikzpicture}
\pgfplotsset{
  predpanel/.style={
    width=7.0cm, height=5.6cm,
    xmin=32, xmax=73, ymin=-12, ymax=16,
    xtick={35,45,55,65}, ytick={-10,-5,0,5,10,15},
    tick align=outside,
    tick label style={font=\footnotesize},
    label style={font=\small},
    title style={font=\small, yshift=-1pt},
    xlabel={linear-probe mIoU (frozen-feature quality)},
    xmajorgrids, ymajorgrids,
    grid style={gray!20, line width=0.4pt},
    axis line style={gray!55, line width=0.5pt},
    xtick pos=bottom, ytick pos=left,
    clip=false,
  },
  surg/.style={only marks, mark=*, mark size=2.2pt, color=predsurg},
  nat/.style={only marks, mark=o, mark size=2.2pt, color=prednat, thick},
  fm/.style={only marks, mark=star, mark size=3.0pt, color=black!60, thick},
}
\tikzset{predlab/.style={font=\scriptsize, text=black!75, inner sep=1pt}}
 
\begin{axis}[predpanel, name=q1,
  title={CholecInstanceSeg},
  ylabel={$\Delta$ = frozen$+$DPT $-$ E2E (mIoU)},
]
  \fill[black!7] (axis cs:32,-1.5) rectangle (axis cs:73,1.5);
  \draw[black!55, line width=0.6pt] (axis cs:32,0) -- (axis cs:73,0);
  \draw[black!70, dashed, line width=0.8pt] (axis cs:45.55,-12) -- (axis cs:45.55,16);
  \node[predlab, anchor=north west] at (axis cs:45.8,-10.4) {$\tau = 45.6$};
  \addplot[surg] coordinates {(58.2,8.5)(54.1,10.4)(39.9,-9.6)};
  \addplot[nat]  coordinates {(53.5,5.1)(48.0,13.4)(36.8,-1.0)(35.3,-1.7)};
  \addplot[fm]   coordinates {(40.6,0.0)};
  \node[predlab, anchor=west]       at (axis cs:58.9,8.5)  {DINOv2 (L)};
  \node[predlab, anchor=north east] at (axis cs:53.6,10.0) {MAE (L)};
  \node[predlab, anchor=north]      at (axis cs:53.5,4.4)  {DINOv3};
  \node[predlab, anchor=west]       at (axis cs:48.7,13.4) {DINOv2 (LVD)};
  \node[predlab, anchor=south]      at (axis cs:39.9,-8.9) {LeJEPA (L)};
  \node[predlab, anchor=north]      at (axis cs:36.0,-2.5) {MAE, LeJEPA (IN)};
  \node[predlab, anchor=south east] at (axis cs:40.3,0.5)  {LEMON-FM};
\end{axis}
 
\begin{axis}[predpanel, name=q2,
  at={($(q1.east)+(0.9cm,0)$)}, anchor=west,
  title={SAR-RARP50},
]
  \fill[black!7] (axis cs:32,-1.5) rectangle (axis cs:73,1.5);
  \draw[black!55, line width=0.6pt] (axis cs:32,0) -- (axis cs:73,0);
  \draw[black!70, dashed, line width=0.8pt] (axis cs:43.95,-12) -- (axis cs:43.95,16);
  \node[predlab, anchor=north west] at (axis cs:44.2,-10.4) {$\tau = 44.0$};
  \addplot[surg] coordinates {(69.4,4.5)(65.7,4.6)(47.6,1.3)};
  \addplot[nat]  coordinates {(58.1,3.4)(54.0,9.6)(52.0,1.0)(43.5,-1.8)};
  \addplot[fm]   coordinates {(52.0,0.7)};
  \node[predlab, anchor=north]      at (axis cs:69.4,3.8)  {DINOv2 (L)};
  \node[predlab, anchor=south]      at (axis cs:65.7,5.3)  {MAE (L)};
  \node[predlab, anchor=north]      at (axis cs:58.1,2.7)  {DINOv3};
  \node[predlab, anchor=south]      at (axis cs:54.0,10.3) {DINOv2 (LVD)};
  \node[predlab, anchor=south]      at (axis cs:47.6,2.0)  {LeJEPA (L)};
  \node[predlab, anchor=north west] at (axis cs:50.6,-1.6) {MAE (IN), LEMON-FM};
  \node[predlab, anchor=north east] at (axis cs:43.2,-2.3) {LeJEPA (IN)};
\end{axis}
 
\node[anchor=north, font=\footnotesize]
  at ($(q1.south west)!0.5!(q2.south east)+(0,-1.25cm)$) {
  \begin{tikzpicture}[baseline]
    \draw[predsurg] plot[mark=*, mark size=2.2pt] coordinates {(0,0.1)};
      \node[anchor=west] at (0.15,0.1) {surgical (LEMON)};
    \draw[prednat, thick] plot[mark=o, mark size=2.2pt] coordinates {(4.3,0.1)};
      \node[anchor=west] at (4.45,0.1) {natural-image};
    \draw[black!60, thick] plot[mark=star, mark size=3.0pt] coordinates {(8.3,0.1)};
      \node[anchor=west] at (8.45,0.1) {LEMON-FM (held out)};
    \fill[black!7] (11.9,0) rectangle (12.26,0.22);
      \node[anchor=west] at (12.32,0.11) {$\pm1.5$ noise};
  \end{tikzpicture}
};
\end{tikzpicture}
\caption{Linear-probe score versus the benefit of freezing over finetuning under a matched DPT decoder. Points above zero are backbones for which freezing wins. The dashed line is the \rev{post-hoc} threshold $\tau$ set on the \emph{other} benchmark (left: from SAR-RARP50; right: from CholecInstanceSeg). The rule ``freeze if right of $\tau$'' is correct wherever a point lies upper-right or lower-left of the two lines, which holds for all seven ViT-B backbones in both panels. Two SAR-RARP50 predictions and both LEMON-FM points fall inside the shaded $\pm1.5$ noise band. (L): LEMON; (IN): ImageNet-1k.}
\label{fig:predictive}
\end{figure}
 
Detection and pose do not have a separate linear-probe measurement, but they use the same task head in both regimes, so the frozen and end-to-end columns of Table~\ref{tab:main} are already a matched-decoder comparison. Across the $28$ ViT-B detection and pose cells, freezing beats finetuning in only three: MAE\,(LEMON) on CholecTrack20 ($42.5$ vs $41.7$), DINOv2\,(LEMON) on m2cai16 ($50.4$ vs $49.7$), and MAE\,(LEMON) on SurgPose ($62.0$ vs $56.5$). In each case this is the backbone with the highest frozen score on that benchmark\rev{, although only the SurgPose difference exceeds the run-to-run band; the two detection differences ($+0.8$, $+0.7$) are well within $\pm\detband$ mAP}. 

\begin{takeaway}{Takeaway 5: \rev{The linear-probe ranking tracks which backbones benefit from freezing}; the threshold itself is task-specific.}
\rev{On both segmentation benchmarks, the backbones that benefit most from freezing are those with the highest linear-probe scores. A post-hoc threshold separates them within and across our two benchmarks, but its leave-one-out accuracy on SAR-RARP50 does not beat always freezing, so we treat the ranking, not the threshold, as the useful signal.}
\end{takeaway}
 
\noindent
Several limitations bound this conclusion. The analysis covers seven backbones and two segmentation benchmarks from two procedures, and \rev{every result comes from a single run. The three backbones that prefer finetuning on CholecInstanceSeg are also among the least-trained checkpoints in our study (Table~\ref{tab:models}), so the linear probe may partly be detecting under-trained pretraining.} Within these limits, a single cheap frozen measurement tracks how much backbones can deteriorate from finetuning, \rev{but it should be tested on held-out backbones and tasks before being used as a decision rule.} 

\subsection{Low-label setting: frozen data efficiency}
\label{sec:data-eff-frozen}

\begin{figure}[t]
\centering
\begin{tikzpicture}
\pgfplotsset{
  depanel/.style={
    width=5.6cm, height=5.0cm,
    xmin=18, xmax=107,
    xtick={25,50,75,100},
    tick align=outside,
    tick label style={font=\footnotesize},
    label style={font=\small},
    title style={font=\small, yshift=-1pt},
    xmajorgrids, ymajorgrids,
    grid style={gray!20, line width=0.4pt},
    axis line style={gray!55, line width=0.5pt},
    xtick pos=bottom, ytick pos=left,
    line width=1.0pt,
    mark size=1.6pt,
  },
  dinov2lemon/.style={color=blue!60!black!85},
  maelemon/.style={color=green!55!black!85},
  lejepalemon/.style={color=violet!70!black},
  dinov3lvd/.style={color=orange!80!black!90, dashed},
  maein1k/.style={color=green!55!black!85, dashed},
}

\begin{axis}[depanel, name=p1,
  title={CholecTrack20 (detection, mAP)},
  ylabel={frozen-backbone performance},
  ymin=21, ymax=46,
]
  \addplot[maelemon]    coordinates {(25,37.1)(50,40.5)(75,41.5)(100,42.5)};
  \addplot[dinov2lemon] coordinates {(25,33.6)(50,37.1)(75,38.7)(100,40.3)};
  \addplot[dinov3lvd]   coordinates {(25,26.6)(50,31.3)(75,33.0)(100,35.7)};
  \addplot[maein1k]     coordinates {(25,24.2)(50,28.3)(75,31.3)(100,32.6)};
  \addplot[lejepalemon] coordinates {(25,23.0)(50,26.1)(75,29.9)(100,28.9)};
\end{axis}

\begin{axis}[depanel, name=p2,
  at={($(p1.east)+(0.9cm,0)$)}, anchor=west,
  title={PhaKIR (pose, mAP)},
  xlabel={fraction of downstream labels (\%)},
  ymin=15, ymax=28,
]
  \addplot[maelemon]    coordinates {(25,26.7)(50,27.0)(75,27.0)(100,27.2)};
  \addplot[dinov2lemon] coordinates {(25,24.0)(50,24.0)(75,25.8)(100,26.2)};
  \addplot[dinov3lvd]   coordinates {(25,20.5)(50,20.0)(75,21.7)(100,22.1)};
  \addplot[maein1k]     coordinates {(25,21.1)(50,24.4)(75,25.0)(100,25.0)};
  \addplot[lejepalemon] coordinates {(25,15.9)(50,17.8)(75,19.4)(100,19.4)};
\end{axis}

\begin{axis}[depanel, name=p3,
  at={($(p2.east)+(0.9cm,0)$)}, anchor=west,
  title={SAR-RARP50 (segmentation, mIoU)},
  ymin=37, ymax=71,
]
  \addplot[dinov2lemon] coordinates {(25,61.4)(50,65.0)(75,67.4)(100,69.4)};
  \addplot[maelemon]    coordinates {(25,53.9)(50,60.8)(75,63.9)(100,65.7)};
  \addplot[dinov3lvd]   coordinates {(25,42.6)(50,50.6)(75,55.7)(100,58.1)};
  \addplot[maein1k]     coordinates {(25,38.4)(50,47.9)(75,50.5)(100,52.0)};
  \addplot[lejepalemon] coordinates {(25,40.6)(50,43.0)(75,44.6)(100,47.6)};
\end{axis}

\node[anchor=north, font=\footnotesize]
  at ($(p1.south west)!0.5!(p3.south east)+(0,-1.35cm)$) {
  \begin{tikzpicture}[baseline]
    \def\sw{0.5}   
    \tikzset{lg/.style={line width=1.0pt}}
    \draw[lg, blue!60!black!85]        (0,0)--(\sw,0);
      \node[anchor=west] at (\sw,0) {DINOv2 (LEMON)};
    \draw[lg, green!55!black!85]       (3.5,0)--(3.5+\sw,0);
      \node[anchor=west] at (3.5+\sw,0) {MAE (LEMON)};
    \draw[lg, violet!70!black]         (6.6,0)--(6.6+\sw,0);
      \node[anchor=west] at (6.6+\sw,0) {LeJEPA (LEMON)};
    \draw[lg, orange!80!black!90, dashed] (0,-0.5)--(\sw,-0.5);
      \node[anchor=west] at (\sw,-0.5) {DINOv3 (LVD)};
    \draw[lg, green!55!black!85, dashed]  (3.5,-0.5)--(3.5+\sw,-0.5);
      \node[anchor=west] at (3.5+\sw,-0.5) {MAE (IN-1k)};
  \end{tikzpicture}
};

\end{tikzpicture}
\caption{Frozen-backbone performance versus downstream label budget. Each line is one backbone; color encodes model family and dashing marks natural-image pretraining.}
\label{fig:dataeff}
\end{figure}
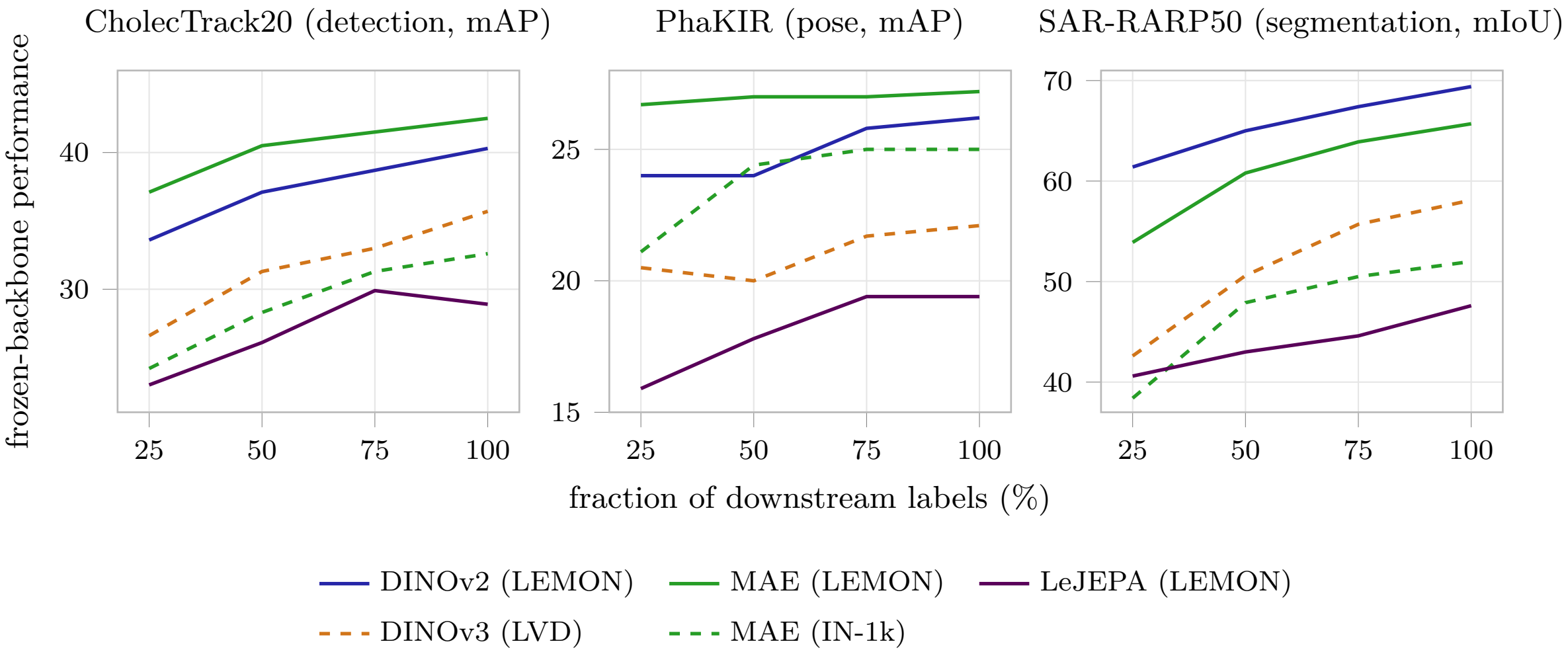

Our results so far suggest that surgical pretraining pays off mainly in the frozen-backbone regime. When, then, is it worth the investment for a practitioner? We answer in the currency practitioners care about: downstream annotation. Freezing the backbone, we train task heads on $25\%$, $50\%$, $75\%$, and $100\%$ of the finetuning labels for three representative benchmarks (Fig.~\ref{fig:dataeff}, Table~\ref{tab:dataeff}).

\begin{table}[t]
\centering
\caption{Frozen-backbone data efficiency. Performance at
$25/50/75/100\%$ of downstream labels. Detection/pose in mAP, segmentation
in mIoU.}
\label{tab:dataeff}
\small
\begin{tabular}{l l cccc}
\toprule
\textbf{Benchmark} & \textbf{Backbone} & 25\% & 50\% & 75\% & 100\% \\
\midrule
\multirow{5}{*}{CholecTrack20}
 & DINOv2 (LEMON) & 33.6 & 37.1 & 38.7 & 40.3 \\
 & DINOv3 (LVD)   & 26.6 & 31.3 & 33.0 & 35.7 \\
 & LeJEPA (LEMON) & 23.0 & 26.1 & 29.9 & 28.9 \\
 & MAE (IN-1k)    & 24.2 & 28.3 & 31.3 & 32.6 \\
 & MAE (LEMON)    & 37.1 & 40.5 & 41.5 & 42.5 \\
\midrule
\multirow{5}{*}{PhaKIR}
 & DINOv2 (LEMON) & 24.0 & 24.0 & 25.8 & 26.2 \\
 & DINOv3 (LVD)   & 20.5 & 20.0 & 21.7 & 22.1 \\
 & LeJEPA (LEMON) & 15.9 & 17.8 & 19.4 & 19.4 \\
 & MAE (IN-1k)    & 21.1 & 24.4 & 25.0 & 25.0 \\
 & MAE (LEMON)    & 26.7 & 27.0 & 27.0 & 27.2 \\
\midrule
\multirow{5}{*}{SAR-RARP50}
 & DINOv2 (LEMON) & 61.4 & 65.0 & 67.4 & 69.4 \\
 & DINOv3 (LVD)   & 42.6 & 50.6 & 55.7 & 58.1 \\
 & LeJEPA (LEMON) & 40.6 & 43.0 & 44.6 & 47.6 \\
 & MAE (IN-1k)    & 38.4 & 47.9 & 50.5 & 52.0 \\
 & MAE (LEMON)    & 53.9 & 60.8 & 63.9 & 65.7 \\
\bottomrule
\end{tabular}
\end{table}

\begin{takeaway}{Takeaway 6: In-domain pretraining is worth roughly $4\times$ the downstream labels in the frozen backbone setting.}
Within \rev{the MAE pair, which shares an objective and differs in} pretraining corpus, the surgically pretrained model reaches at $25\%$ of labels what its natural-image counterpart attains only at $100\%$.
\end{takeaway}

\noindent
In-domain pretraining does not help end-to-end finetuning, but it buys clear gains in label efficiency. MAE\,(LEMON) at $25\%$ of labels exceeds MAE\,(IN-1k) at $100\%$ on all three benchmarks: CholecTrack20 ($37.1$ vs \rev{$32.6$}), PhaKIR ($26.7$ vs $25.0$), and SAR-RARP50 ($53.9$ vs $52.0$). On SAR-RARP50, DINOv2\,(LEMON) at $25\%$ ($61.4$) exceeds \emph{every} natural-image backbone at $100\%$. The frozen advantage of Takeaway~1 is therefore not a fixed offset that more annotation gradually erodes; it is a gap that a realistic labeling budget does not close. This directly monetizes unlabeled surgical pretraining data against annotation cost, the more expensive resource in most surgical settings. \rev{We note that this rests on a single pair, and that MAE\,(LEMON) also received more pretraining steps than MAE\,(IN-1k) (Table~\ref{tab:models}), so part of the gap may reflect compute.}

\noindent
The equivalence is a statement about \rev{this matched pair}, not a property of every surgically pretrained backbone. LeJEPA\,(LEMON), whose pretraining budget is roughly $8\times$ smaller than that of the other backbones, sits below both natural-image models at every budget on \rev{CholecTrack20 and PhaKIR, and at every budget but $25\%$ on SAR-RARP50}. In-domain data buys a label-efficiency advantage over an equivalently trained natural-image model; it does not compensate for a weaker pretraining recipe. 

\begin{takeaway}{Takeaway 7: More labels do not repair weak features, and rankings are budget-stable.}
Curves converge to \emph{different} asymptotes rather than a common ceiling, and backbone rankings at $25\%$ are essentially preserved at $100\%$.
\end{takeaway}

\noindent
Gains decelerate uniformly; DINOv3 on SAR-RARP50, for example, adds $+8.0$, $+5.1$, and $+2.4$ across successive increments. Meanwhile, the matched-pair gap between surgical and natural-image backbones persists rather than closing. MAE\,(LEMON) leads MAE\,(IN-1k) by $12.9$ at $25\%$ and still by $9.9$ at $100\%$ on CholecTrack20, and by $15.5$ then $13.7$ on SAR-RARP50. In the frozen regime, once the head has enough data to fit, additional labels cannot recover what the features lack.

\noindent
PhaKIR is the limiting case. MAE\,(LEMON) moves only from $26.7$ to $27.2$ across a $4\times$ increase in labels, indicating a task bottlenecked by feature quality (or intrinsic difficulty), not annotation. Its matched-pair gap is also the one that does narrow ($5.6\!\rightarrow\!2.2$), precisely because the surgical backbone has already saturated while the natural-image one is still climbing. \rev{As described in Sec.~\ref{sec:data}, PhaKIR is evaluated on a held-out training video (Video~13), with label fractions sampled by video, so its curves are likely noisier than the others.}

\noindent
Two consequences follow. First, for frozen deployment on a saturated task, annotation budget \rev{may be} better spent on pretraining than labeling. Second, rankings are stable across budgets, with only \rev{two curve crossings across all three benchmarks, both within the run-to-run band}. A $25\%$-budget frozen evaluation is therefore a \rev{promising}, $4\times$-cheaper protocol for screening backbones\rev{, at least on these benchmarks}, which is useful given the cost of exhaustive benchmarking. We repeat this sweep under end-to-end finetuning in Appendix~\ref{app:dataeff-e2e}, where the picture differs: finetuning lets weaker backbones catch up, so the spread between backbones narrows\rev{\ on SAR-RARP50, though not on the other two benchmarks}.
\subsection{Acquiring good features I: pretraining-corpus composition}
\label{sec:corpus}

The previous experiments showed that frozen feature quality is a useful indicator of both data efficiency and end-to-end finetuning performance. How, then, can a practitioner improve a VFM's feature quality through the choice of pretraining data? We focus on one concrete question: does adding natural images to a surgical corpus improve representation quality for downstream surgical tasks?

We train LeJEPA under the same compute and data budget on three pretraining corpora: surgical data only, IN-1k only, and a mixture of both. Intuitively, natural images should let the model ``understand'' the world more comprehensively than surgical data alone. We evaluate the three resulting models on all six benchmarks, under both the frozen and end-to-end regimes (Table~\ref{tab:corpus}, Fig.~\ref{fig:corpus}). To keep the comparison fair, \rev{all three runs use the same number of gradient steps, and the mixture (${\approx}3.2$M images) is close in size to LEMON ($3.4$M)}. \rev{We visualize the run-to-run bands of Sec.~\ref{sec:protocols} in Fig.~\ref{fig:corpus}.}

\begin{table}[t]
\centering
\caption{LeJEPA pretraining-corpus ablation (1$\times$H200, 100 epochs).
Frozen and end-to-end performance for surgical-only / IN-1k-only /
surgical$+$IN-1k mixture. Best per row in \textbf{bold}. \rev{Surgical-only and IN-1k-only columns are the LeJEPA results of Table~\ref{tab:main}.}}
\label{tab:corpus}
\small
\begin{tabular}{l ccc c ccc}
\toprule
& \multicolumn{3}{c}{\textbf{Frozen}} & & \multicolumn{3}{c}{\textbf{End-to-end}} \\
\cmidrule(lr){2-4}\cmidrule(lr){6-8}
\textbf{Benchmark} & Surg. & IN-1k & Mix & & Surg. & IN-1k & Mix \\
\midrule
CholecTrack20     & 28.9 & 27.9 & \textbf{32.5} & & 30.6 & 31.7 & \textbf{32.0} \\
m2cai16           & 47.0 & 42.4 & \textbf{47.7} & & 47.4 & 45.9 & \textbf{47.8} \\
SurgPose          & \textbf{38.8} & 38.2 & 38.2 & & 44.5 & \textbf{45.2} & 43.5 \\
PhaKIR            & 19.4 & \textbf{20.6} & 19.2 & & 37.8 & \textbf{41.3} & 39.8 \\
CholecInstanceSeg & 39.9 & 35.3 & \textbf{43.9} & & 67.2 & \textbf{67.3} & \textbf{67.3} \\
SAR-RARP50        & 47.6 & 43.5 & \textbf{51.1} & & 72.1 & \textbf{73.3} & 72.8 \\
\bottomrule
\end{tabular}
\end{table}

\definecolor{corpmix}{HTML}{4C72B0}
\definecolor{corpin1k}{HTML}{C44E52}

\begin{figure}[t]
\centering
\begin{tikzpicture}
\pgfplotsset{
  corpuspanel/.style={
    xbar,
    bar width=6.5pt,
    width=6.6cm, height=5.6cm,
    xmin=-5.4, xmax=5.4,
    ymin=-0.6, ymax=5.6,
    ytick={0,1,2,3,4,5},
    xtick={-4,-2,0,2,4},
    tick align=outside,
    tick label style={font=\footnotesize},
    label style={font=\small},
    title style={font=\small, yshift=-1pt},
    xlabel={$\Delta$ vs.\ surgical-only},
    xmajorgrids,
    grid style={gray!20, line width=0.4pt},
    axis line style={gray!55, line width=0.5pt},
    xtick pos=bottom, ytick pos=left,
    axis on top=false,
    clip=false,
  },
}

\begin{axis}[corpuspanel, name=c1,
  title={Frozen},
  yticklabels={SurgPose, PhaKIR, CholecTrack20, m2cai16, CholecInstSeg, SAR-RARP50},
]
  \fill[black!8] (axis cs:-1.5,-0.6) rectangle (axis cs:1.5,1.5);
  \fill[black!8] (axis cs:-\detband,1.5) rectangle (axis cs:\detband,3.5);
  \fill[black!8] (axis cs:-1.5,3.5) rectangle (axis cs:1.5,5.6);
  \draw[black!55, line width=0.7pt] (axis cs:0,-0.6) -- (axis cs:0,5.6);
  \draw[gray!45, dashed, line width=0.4pt] (axis cs:-5.4,3.5) -- (axis cs:5.4,3.5);
  \draw[gray!45, dashed, line width=0.4pt] (axis cs:-5.4,1.5) -- (axis cs:5.4,1.5);
  \addplot[fill=corpin1k, draw=corpin1k!60!black, line width=0.3pt] coordinates {
    (-4.1,5) (-4.6,4) (-4.6,3) (-1.0,2) (1.2,1) (-0.6,0)};
  \addplot[fill=corpmix, draw=corpmix!60!black, line width=0.3pt] coordinates {
    (3.5,5) (4.0,4) (0.7,3) (3.6,2) (-0.2,1) (-0.6,0)};
\end{axis}

\begin{axis}[corpuspanel, name=c2,
  at={($(c1.east)+(0.7cm,0)$)}, anchor=west,
  title={End-to-end},
  yticklabels={},
]
  \fill[black!8] (axis cs:-1.5,-0.6) rectangle (axis cs:1.5,1.5);
  \fill[black!8] (axis cs:-\detband,1.5) rectangle (axis cs:\detband,3.5);
  \fill[black!8] (axis cs:-1.5,3.5) rectangle (axis cs:1.5,5.6);
  \draw[black!55, line width=0.7pt] (axis cs:0,-0.6) -- (axis cs:0,5.6);
  \draw[gray!45, dashed, line width=0.4pt] (axis cs:-5.4,3.5) -- (axis cs:5.4,3.5);
  \draw[gray!45, dashed, line width=0.4pt] (axis cs:-5.4,1.5) -- (axis cs:5.4,1.5);
  \addplot[fill=corpin1k, draw=corpin1k!60!black, line width=0.3pt] coordinates {
    (1.2,5) (0.1,4) (-1.5,3) (1.1,2) (3.5,1) (0.7,0)};
  \addplot[fill=corpmix, draw=corpmix!60!black, line width=0.3pt] coordinates {
    (0.7,5) (0.1,4) (0.4,3) (1.4,2) (2.0,1) (-1.0,0)};
  \node[rotate=-90, font=\scriptsize\itshape, text=gray!70!black]
    at (axis cs:5.9,4.5) {seg.};
  \node[rotate=-90, font=\scriptsize\itshape, text=gray!70!black]
    at (axis cs:5.9,2.5) {det.};
  \node[rotate=-90, font=\scriptsize\itshape, text=gray!70!black]
    at (axis cs:5.9,0.5) {pose};
\end{axis}

\node[anchor=north, font=\footnotesize]
  at ($(c1.south west)!0.5!(c2.south east)+(0,-1.15cm)$) {
  \begin{tikzpicture}[baseline]
    \fill[corpmix]  (0,0) rectangle (0.36,0.22);
      \node[anchor=west] at (0.42,0.11) {surgical $+$ IN-1k mixture};
    \fill[corpin1k] (4.6,0) rectangle (4.96,0.22);
      \node[anchor=west] at (5.02,0.11) {IN-1k only};
    \fill[black!8]  (7.6,0) rectangle (7.96,0.22);
      \node[anchor=west] at (8.02,0.11) {noise band ($\pm\detband$ det., $\pm\segband$ pose/seg.)};
  \end{tikzpicture}
};

\end{tikzpicture}
\caption{Corpus-composition effects as deltas relative to surgical-only pretraining (vertical line at zero). Bars right of zero mean the corpus outperforms surgical-only; the shaded band marks \rev{the run-to-run band ($\pm\detband$ mAP for detection, $\pm\segband$ for pose and segmentation)}, and dashed lines separate task families. Frozen (left): the mixture is at or above surgical-only everywhere except the two pose tasks, while IN-1k-only hurts on five of six benchmarks. End-to-end (right): all deltas sit within the \rev{band} except PhaKIR, which favors natural-image pretraining.}
\label{fig:corpus}
\end{figure}
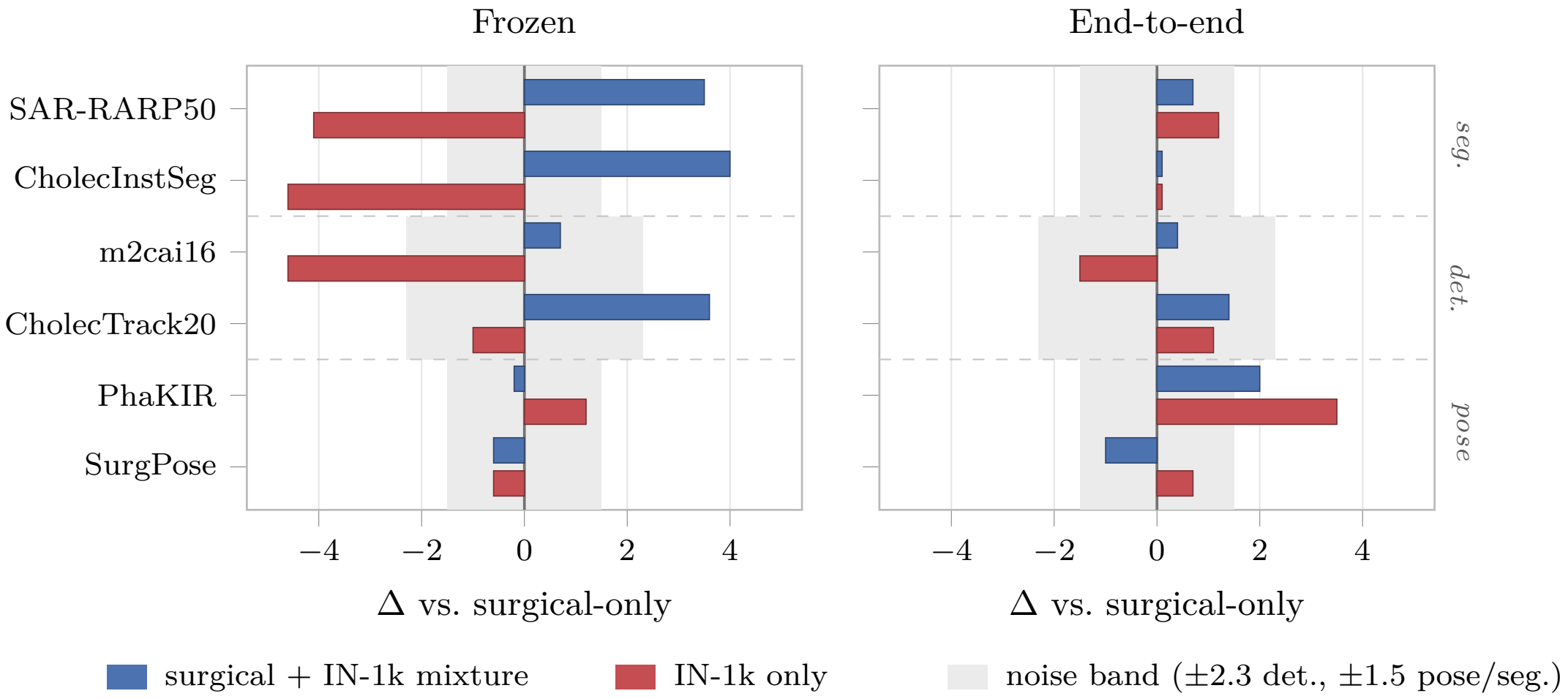

\begin{takeaway}{Takeaway 8: Adding natural images to surgical pretraining can improve downstream performance, especially for a frozen backbone.}
The mixture never loses beyond noise and is the best frozen corpus on four of six benchmarks, with its clearest gains on the two linear-probe segmentation tasks, where it beats both single-source corpora.
\end{takeaway}

\noindent
Under a frozen backbone, the mixture is the best performing corpus on both detection benchmarks and both segmentation benchmarks\rev{, with gains beyond the run-to-run band on CholecTrack20 ($+3.6$ mAP) and both segmentation tasks}. The gains are largest on segmentation. On CholecInstanceSeg and SAR-RARP50 the mixture improves frozen mIoU by $+4.0$ and $+3.5$ over surgical-only, and exceeds both single-source models. Notably, IN-1k-only is worse than surgical-only by a similar margin on these two tasks, so the mixture is not simply interpolating between its parents. A plausible reading is that the object diversity in ImageNet-1k yields features that are more linearly separable for surgical segmentation. The mixture loses only on SurgPose and PhaKIR, and by small margins ($-0.6$ and $-1.4$ relative to the best single corpus). PhaKIR is the one benchmark that consistently favors natural-image pretraining elsewhere in this paper.

\begin{takeaway}{Takeaway 9: The benefit of mixing surgical and natural data is present only in the frozen backbone setting.}
Under end-to-end finetuning, corpus composition has no effect beyond noise\rev{, except on PhaKIR}.
\end{takeaway}

\noindent
Under finetuning, \rev{the spread across the three corpora is within the run-to-run band on four of six benchmarks (CholecTrack20 $1.4$ and m2cai16 $1.9$ mAP; SAR-RARP50 $1.2$ mIoU)}, and CholecInstanceSeg is a three-way tie to within $0.1$. This mirrors Takeaway~1 at the level of pretraining data: whatever the corpus, finetuning largely equalizes it. The two exceptions are SurgPose, where the spread is a borderline $1.7$ points, and PhaKIR, where IN-1k-only leads the next-best corpus by $1.5$ points\rev{\ and surgical-only by $3.5$} (and by $1.2$ when frozen). The latter is again consistent with PhaKIR favoring natural-image pretraining.

\subsection{Acquiring good features II: \rev{data-efficient} continued pretraining}
\label{sec:continued}

Not every practitioner has large-scale data to train a VFM from scratch. A more common situation, especially in low-resource domains, is access to a public generalist checkpoint together with a modest amount of in-domain data. For instance, a research lab may partner with a single surgeon who provides roughly $100$k images. We therefore ask whether \emph{continued pretraining} of an off-the-shelf MAE\,(IN-1k, $1600$ epochs) on surgical data can approach from-scratch domain pretraining. We continue pretraining at a low constant learning rate ($10^{-6}$; effective batch scale $1.6\times10^{-5}$, no schedule) and vary two factors: the initialization (the off-the-shelf checkpoint versus random initialization) and the adaptation corpus (the full $3.4$M images from LEMON versus a randomly sampled $100$k subset). All four runs use the same number of gradient steps, $39{,}050$ iterations, which is $50$ epochs of $781$ iterations. Compute is therefore held fixed, and only initialization and data composition differ. \rev{We draw a single random subset, and each configuration is a single run.} We evaluate linear-probe mIoU on two downstream segmentation tasks from different procedures: CholecInstanceSeg (cholecystectomy) and SAR-RARP50 (robot-assisted prostatectomy) (Table~\ref{tab:continued}).

\begin{table}[t]
\centering
\caption{Continued pretraining on surgical data, linear-probe mIoU at the final checkpoint. All adaptation runs use $39{,}050$ gradient steps, so the four lower rows are compute-matched and differ only in initialization and adaptation corpus. For reference, MAE\,(LEMON) pretrained from scratch for $400$ epochs ($8\times$ the gradient steps) scores $54.1$ and $65.7$. The $100$k subset helps the cholecystectomy task, but on the prostatectomy task it leaves the model where it started.}
\label{tab:continued}
\small
\begin{tabular}{l l cc}
\toprule
Initialization & Adaptation data & CholecInstanceSeg & SAR-RARP50 \\
\midrule
MAE (IN-1k) & none (off-the-shelf) & 43.0 & 56.0 \\
\midrule
MAE (IN-1k) & full $3.4$M corpus   & 49.8 & \textbf{63.0} \\
MAE (IN-1k) & random $100$k subset & \textbf{53.4} & 56.1 \\
\midrule
random      & full $3.4$M corpus   & 30.4 & 35.1 \\
random      & random $100$k subset & 31.4 & 34.4 \\
\bottomrule
\end{tabular}
\end{table}

\begin{takeaway}{Takeaway 10: At a fixed compute budget, adapting a public checkpoint beats training from scratch on the same data by a wide margin.}
Continuing to pretrain from an off-the-shelf MAE\,(IN-1k) reaches $19$ to $28$ mIoU higher than pretraining from random initialization for the same number of gradient steps, on both segmentation benchmarks. From-scratch pretraining closes this gap only with several times more compute.
\end{takeaway}

The generalist initialization is worth $19$ to $28$ mIoU at this budget, which is larger than any effect of the adaptation corpus. From-scratch pretraining is not hopeless, but it is expensive: MAE\,(LEMON) reaches $54.1$ and $65.7$ only after $400$ epochs, $8\times$ the gradient steps used here. A second observation follows from the bottom two rows. From random initialization, corpus size is irrelevant: $3.4$M versus $100$k gives $30.4$ versus $31.4$ on CholecInstanceSeg and $35.1$ versus $34.4$ on SAR-RARP50. Both runs are simply undertrained, and nothing about the data can distinguish them. Corpus scale therefore only begins to matter once the model starts from features that are already useful.

\begin{takeaway}{Takeaway 11: \rev{Continued pretraining on $100$k images} recovers most of the domain-pretraining benefit, but only for \rev{the} target that resembles the adaptation data.}
On CholecInstanceSeg, continued pretraining on a random $100$k subset reaches $53.4$ mIoU, within $\sim\!0.7$ points of a specialist pretrained from scratch on the full corpus ($54.1$), for a small fraction of the data and \rev{$8\times$ fewer gradient steps}. On SAR-RARP50 the same subset reaches $56.1$, indistinguishable from its $56.0$ starting point, while the full corpus reaches $63.0$.
\end{takeaway}

Starting from a downloadable generalist checkpoint, \rev{$100$k in-domain images close $10.4$ of the $11.1$ mIoU gap to the from-scratch specialist} on CholecInstanceSeg. Composed with the frozen data-efficiency result of Sec.~\ref{sec:data-eff-frozen}, this suggests a low-resource recipe \rev{worth trying}: cheaply upgrade a public backbone's frozen features, which are then worth $\sim\!4\times$ the downstream labels. The recipe is contingent on the visual similarity between the downstream dataset and the adaptation corpus, however. When the two are mismatched, continued pretraining is ineffective, as Takeaway~12 shows.

\begin{takeaway}{Takeaway 12: What a small adaptation set is worth \rev{appears to depend} on how visually similar it is to the target task, not on how large it is.}
A random $100$k subset improves CholecInstanceSeg, which resembles the adaptation images, by $+10.4$ mIoU, yet leaves the visually dissimilar SAR-RARP50 essentially unchanged ($+0.1$).
\end{takeaway}

The two continued-pretraining runs use identical learning rate, batch size, and number of gradient steps; they differ only in which images the subset happens to contain. The reversal across benchmarks therefore cannot be explained by the pretraining objective or by \rev{the optimization settings. A likely} explanation is visual similarity. As we quantify in Sec.~\ref{sec:distance}, the $100$k subset is closer than the full corpus to CholecInstanceSeg, but substantially farther from SAR-RARP50. Continued pretraining pays off when the adaptation corpus has a low distribution distance to the downstream dataset, and this is cheap to check before committing the compute. The practical recommendation follows: when adapting on a small in-domain set, it should resemble the deployment procedure. \rev{We note that this rests on one random subset and a single run per configuration.}

One caveat concerns \rev{cost}. The saving is in data, not in compute\rev{, relative to adapting on the full corpus (relative to pretraining from scratch, it is also $8\times$ fewer steps)}. The benefit above requires the full $39{,}050$-iteration budget even though only $100$k unique images are used, so each image is revisited roughly $1{,}600$ times. Adapting for $50$ passes over the subset instead, a $32\times$ smaller budget, produces no improvement on either benchmark (Appendix~\ref{app:true-epoch}). A practitioner with $100$k images should therefore plan for the same number of gradient steps as a full-corpus run, not the same number of epochs. We also provide detailed continued pre-training experiments in Appendix~\ref{app:continued-traj}. 

\subsection{Can visual similarity predict any of this?}
\label{sec:distance}

The previous two sections \rev{suggested} two \rev{things}. Corpus composition matters when choosing which model to use (Sec.~\ref{sec:corpus}), and a small adaptation set helps only when it resembles the deployment domain (Sec.~\ref{sec:continued}). Both facts, however, were established only after expensive pretraining, finetuning, and evaluation. Can the same decisions be made in advance, from images alone? We measure the distribution distance between each pretraining corpus and each downstream benchmark to ask two questions. First, is this distance indicative of which corpus to pretrain from? Second, can it predict how much in-domain pretraining will help?

We compute a Fr\'echet distance between corpus and benchmark features, the same estimator that underlies FID, in two feature spaces. The first is Inception-V3 pool3, the standard choice. The second is DINOv2 ViT-B/14, which \citet{stein2023exposing} show tracks perceptual judgments considerably better, and which is also the space in which LVD-style retrieval curation is performed. Fr\'echet estimates are biased upward at small sample sizes, and our pools range from $100$k to $3.4$M images. We therefore draw the same number of images ($2000$) from every pool and report the mean and standard deviation over five seeds. Table~\ref{tab:distance} gives the full matrix.

\begin{table}[t]
\centering
\caption{Fr\'echet distance between pretraining corpora (columns) and downstream benchmarks (rows), in two feature spaces. Lower is more similar. All entries use $2000$ images per pool, five seeds; standard deviations are below $2$ for Inception and below $9$ for DINOv2. Both feature spaces agree on every ordering that matters, including that the $100$k subset is closer than the full corpus to four benchmarks but farther from SAR-RARP50.}
\label{tab:distance}
\small
\begin{tabular}{l ccc c ccc}
\toprule
& \multicolumn{3}{c}{\textbf{Fr\'echet -- Inception-V3}} & & \multicolumn{3}{c}{\textbf{Fr\'echet -- DINOv2}} \\
\cmidrule(lr){2-4}\cmidrule(lr){6-8}
\textbf{Benchmark} & IN-1k & LEMON & LEMON-$100$k & & IN-1k & LEMON & LEMON-$100$k \\
\midrule
CholecTrack20     & 213.4 & 92.4  & \textbf{79.8}  & & 3256 & 340  & \textbf{273} \\
m2cai16           & 223.3 & 103.7 & \textbf{95.9}  & & 3261 & 372  & \textbf{318} \\
SurgPose          & 294.1 & \textbf{206.5} & 217.8 & & 3332 & \textbf{1988} & 2019 \\
PhaKIR            & 208.6 & 76.1  & \textbf{69.0}  & & 2913 & 345  & \textbf{302} \\
CholecInstanceSeg & 215.8 & 96.3  & \textbf{84.9}  & & 3192 & 355  & \textbf{297} \\
SAR-RARP50        & 268.6 & \textbf{101.7} & 113.5 & & 3039 & \textbf{465}  & 488 \\
\bottomrule
\end{tabular}
\end{table}

As a sanity check, the distances behave sensibly. LEMON is closer than IN-1k to all six surgical benchmarks in both feature spaces. The separation is much larger in DINOv2 space (roughly $10\times$) than in Inception space (roughly $2\times$), consistent with DINOv2 being the more discriminative representation. SurgPose is a clear outlier: at $1988$ it is four to six times farther from LEMON than any other benchmark, which is reasonable because SurgPose is \rev{ex-vivo data recorded on a research robot rather than in-vivo surgery}. The two feature spaces also agree on every relative ordering, including the one that matters most below.

\begin{takeaway}{Takeaway 13: Corpus-target distance predicts \emph{which} adaptation corpus to choose, but not \emph{how much} in-domain pretraining will help.}
For a fixed benchmark, the closer of two corpora is the one that adapts better, in both feature spaces\rev{\ and in both of the two comparisons we can make}. Across benchmarks, distance carries no signal about the size of the in-domain pretraining benefit.
\end{takeaway}

Whether the full corpus or the $100$k subset is closer depends on the target: the subset is closer for four benchmarks but farther for SAR-RARP50, in both feature spaces. On CholecInstanceSeg the subset is closer ($84.9$ vs $96.3$ Inception; $297$ vs $355$ DINOv2), and the subset is what adapts better ($53.4$ vs $49.8$ mIoU). On SAR-RARP50 the full corpus is closer ($101.7$ vs $113.5$; $465$ vs $488$), and the full corpus is what adapts better ($63.0$ vs $56.1$). A practitioner choosing between candidate adaptation sets can therefore rank them by distance to the target without running full pretraining\rev{; in both of our comparisons the ranking held, though two comparisons are too few to know how reliably}.

Distance does not, however, predict effect size, and there are inconsistencies. The clearest counterexample is PhaKIR: it is the benchmark closest to LEMON in Inception space, yet it gains the least from surgical pretraining and is the one task where natural-image pretraining wins outright. Two confounding factors likely explain this: the domain gap (how different PhaKIR is from a pretraining corpus) and the task type and difficulty.

\subsection{The finetuning recipe: learning-rate strategy}
\label{sec:lr}

A practitioner committed to end-to-end finetuning still has to choose a learning-rate strategy. We take MAE (1.6k epochs) off the shelf and compare three strategies on three benchmarks: (1)~a constant learning rate across backbone and head, (2)~a split rate of $10^{-6}$ for the backbone and $10^{-4}$ for the head, and (3)~layer-wise learning rate decay~\citep{howard2018universal}. Results are shown in Table~\ref{tab:lr}. 

\begin{table}[t]
\centering
\caption{End-to-end finetuning under three learning-rate strategies \rev{(mAP for CholecTrack20 and PhaKIR; mIoU for SAR-RARP50)} using MAE (IN-1k) 1.6k epochs off the shelf.
Best per row in \textbf{bold}.}
\label{tab:lr}
\small
\begin{tabular}{l ccc}
\toprule
\textbf{Benchmark} & Constant & Split ($10^{-6}/10^{-4}$) & Layer-wise decay \\
\midrule
CholecTrack20 & 40.6 & \textbf{40.8} & 40.7 \\
PhaKIR        & 44.9 & 32.5 & \textbf{45.5} \\
SAR-RARP50    & 71.8 & 75.9 & \textbf{78.8} \\
\bottomrule
\end{tabular}
\end{table}

\begin{takeaway}{Takeaway 14: There is no universally best strategy;
layer-wise decay is the only never-poor choice.}
The three benchmarks tell three different stories, and only layer-wise decay avoids a subpar outcome on all of them\rev{, on the one checkpoint we tested}.
\end{takeaway}

\noindent
On CholecTrack20 the strategies are indistinguishable ($40.6/40.8/40.7$): this task's finetuning is not limited by the learning-rate strategy. On SAR-RARP50 the ordering is cleanly monotonic ($71.8\!\rightarrow\!75.9\!\rightarrow\!78.8$). A single aggressive learning rate perturbs the backbone too much, and progressively protecting it, first uniformly and then more for early layers, monotonically recovers performance. Layer-wise decay's edge suggests early features are the ones most worth preserving. PhaKIR breaks this pattern. Constant and layer-wise decay tie ($44.9$ vs $45.5$) while the split strategy collapses by $\sim\!12$ points. One plausible explanation is that PhaKIR has the weakest frozen features in our study, so near-freezing the backbone caps performance near that ceiling; as this rests on a single MAE checkpoint, we do not include it in our guideline. We analyze this case in Appendix~\ref{app:freeze-partition}.

\subsection{Synthesis: \rev{what the evidence supports}}
\label{sec:synthesis}

\rev{Most of our results come from single runs, and several comparisons involve checkpoints that differ in more than one factor; we flag these explicitly so that practitioners can weigh each finding accordingly.}

Across the experiments reported above, there is a recurring pattern: how much a backbone \rev{benefits from being} perturbed \rev{tracks} the quality of its frozen features. When those features are strong, the backbone should \rev{generally} be left alone. Given an adequate decoder, freezing \rev{outperforms our} end-to-end finetuning \rev{recipe} for strong backbones on both segmentation benchmarks. Freezing is also the label-efficient choice, since in-domain pretraining is worth roughly $4\times$ the downstream annotation in the frozen regime\rev{\ for our MAE pair}.

When frozen features are weak, the backbone has to be adapted, and the options depend on what the practitioner has. If in-domain data is available, the cheapest route is to improve the features before spending labels. Continued pretraining from an off-the-shelf MAE\,(IN-1k) at a low learning rate recovers most of the benefit of from-scratch domain pretraining\rev{, closing $10.4$ of $11.1$ mIoU on CholecInstanceSeg, from a $100$k-image unlabeled subset}. This holds only when the adaptation data resembles the target procedure; on the mismatched task the same subset does nothing. The visual-distance measurements of Sec.~\ref{sec:distance} explain part of this: distance to the corpus tells a practitioner which of two corpora to adapt on, though not how large the benefit will be. When pretraining from scratch, mixing natural images into the surgical corpus improves frozen features at no cost to the total data budget\rev{, at least for LeJEPA}. Under finetuning, the corpus washes out.

Initialization is the largest single factor we measured. At a matched compute budget, adapting from a public checkpoint beats training from random initialization by $19$ to $28$ mIoU. When no in-domain data is available for pretraining, we therefore recommend starting from a strong generalist backbone rather than a surgically pretrained one, since the two perform similarly once finetuned end-to-end. In every case, the first step is the same and cheap to act on: measure the frozen backbone with a task-specific head, and let that number \rev{inform} whether, and how much, to adapt.
\section{Conclusion}
\label{sec:conclusion}

We set out not to find the single best surgical VFM, but to understand how a practitioner should use one. Across eight backbones, six benchmarks, and both training regimes, one pattern keeps coming up: how much \rev{a backbone gains from adaptation} tracks how good its frozen features already are, and that quality is cheap to measure. \rev{On both segmentation benchmarks, the backbones with the strongest linear-probe scores were those better off frozen, making frozen-feature quality a useful, if not yet validated, guide to whether to freeze.} Our results also push back on some widely-held beliefs about adopting VFMs for surgical applications. In-domain pretraining helps most in the frozen regime\rev{, and how much it helps depends on the starting checkpoint}, a surgical backbone is not always better than an off-the-shelf one, and a strong generalist recipe can match in-domain pretraining once the backbone is finetuned. Two further experiments sharpen the picture for data-constrained practitioners. Continued pretraining an off-the-shelf checkpoint on \rev{a $100$k-image in-domain subset recovered} most of the benefit of pretraining from scratch\rev{\ on the target procedure those images resembled}. But the visual similarity between corpus and target, measured by Fr\'echet distance, tells you which corpus to adapt on rather than how much it will help.

Our study has limitations that also point to future work. The six benchmarks skew toward cholecystectomy and instrument-centric tasks. \rev{Most results come from single runs; we report run-to-run bands ($\pm\detband$ mAP for detection, $\pm\segband$ for pose and segmentation) and treat smaller differences as ties, but the sharper claims should be replicated before they are read as exact effect sizes. All end-to-end runs share one finetuning recipe without data augmentation, and the pretrained checkpoints differ in data scale and compute as well as objective, so we read differences between them descriptively rather than causally.} We study the two ends of the adaptation spectrum, a frozen backbone and full end-to-end finetuning, with learning-rate modulation as the only intermediate. Parameter-efficient methods (LoRA, adapters, prompt tuning) and partial unfreezing are natural intermediate points on this spectrum, and testing whether frozen-feature quality also predicts how many parameters to adapt is important future work. We hope \rev{these findings help} the community use surgical VFMs more deliberately and effectively.

\subsubsection*{Broader Impact Statement}
Our study concerns how to evaluate and adapt vision backbones for surgical computer vision, a safety-critical domain with real clinical risk. A central finding is that a common evaluation protocol can overstate the benefit of fine-tuning and obscure differences in backbone quality. \rev{Our goal was to report these observations honestly, together with their limits, since deployment decisions in surgery should be grounded in empirical evidence.} At the same time, our benchmarks are drawn from a relatively small amount of procedures, so our recommendations should be validated on the target procedure and patient population before any clinical use, and none of our models is intended for deployment as-is. \rev{In particular, the freeze-versus-finetune patterns we report are specific to the benchmarks, backbones, and training recipes we studied, and should not be read as deployment guidance for other procedures or tasks.} We use only publicly available, de-identified surgical datasets under their respective licenses, and we release code and weights to support reproducibility.

\bibliography{main}

\begin{thebibliography}{48}
\providecommand{\natexlab}[1]{#1}
\providecommand{\url}[1]{\texttt{#1}}
\expandafter\ifx\csname urlstyle\endcsname\relax
  \providecommand{\doi}[1]{doi: #1}\else
  \providecommand{\doi}{doi: \begingroup \urlstyle{rm}\Url}\fi

\bibitem[Acar et~al.(2025)Acar, Smith, Al-Zogbi, Watts, Li, Li, Yilmaz, Scheikl, d’Almeida, Sharma, et~al.]{acar2025monocular}
Ayberk Acar, Mariana Smith, Lidia Al-Zogbi, Tanner Watts, Fangjie Li, Hao Li, Nural Yilmaz, Paul~Maria Scheikl, Jesse~F d’Almeida, Susheela Sharma, et~al.
\newblock From monocular vision to autonomous action: Guiding tumor resection via 3d reconstruction.
\newblock In \emph{2025 IEEE/RSJ International Conference on Intelligent Robots and Systems (IROS)}, pp.\  21714--21720. IEEE, 2025.

\bibitem[Alabi et~al.(2025)Alabi, Toe, Zhou, Budd, Raison, Shi, and Vercauteren]{alabi2025cholecinstanceseg}
Oluwatosin Alabi, Ko~Ko~Zayar Toe, Zijian Zhou, Charlie Budd, Nicholas Raison, Miaojing Shi, and Tom Vercauteren.
\newblock Cholecinstanceseg: A tool instance segmentation dataset for laparoscopic surgery.
\newblock \emph{Scientific Data}, 12\penalty0 (1):\penalty0 825, 2025.

\bibitem[Allan et~al.(2020)Allan, Kondo, Bodenstedt, Leger, Kadkhodamohammadi, Luengo, Fuentes, Flouty, Mohammed, Pedersen, et~al.]{endovis18}
Max Allan, Satoshi Kondo, Sebastian Bodenstedt, Stefan Leger, Rahim Kadkhodamohammadi, Imanol Luengo, Felix Fuentes, Evangello Flouty, Ahmed Mohammed, Marius Pedersen, et~al.
\newblock 2018 robotic scene segmentation challenge.
\newblock \emph{arXiv preprint arXiv:2001.11190}, 2020.

\bibitem[Balestriero \& LeCun(2025)Balestriero and LeCun]{balestriero2025lejepa}
Randall Balestriero and Yann LeCun.
\newblock Lejepa: Provable and scalable self-supervised learning without the heuristics.
\newblock \emph{arXiv preprint arXiv:2511.08544}, 2025.

\bibitem[Bati{\'c} et~al.(2024)Bati{\'c}, Holm, {\"O}zsoy, Czempiel, and Navab]{batic2024endovit}
Dominik Bati{\'c}, Felix Holm, Ege {\"O}zsoy, Tobias Czempiel, and Nassir Navab.
\newblock Endovit: pretraining vision transformers on a large collection of endoscopic images.
\newblock \emph{International Journal of Computer Assisted Radiology and Surgery}, 19\penalty0 (6):\penalty0 1085--1091, 2024.

\bibitem[Bian et~al.(2024)Bian, Peng, Zhang, Li, and Li]{bian2024algorithms}
Gui-Bin Bian, Yaqin Peng, Li~Zhang, Jun Li, and Zhen Li.
\newblock Algorithms in surgical action recognition: A survey.
\newblock In \emph{2024 IEEE International Conference on Real-time Computing and Robotics (RCAR)}, pp.\  366--371. IEEE, 2024.

\bibitem[Che et~al.(2026)Che, Wang, Vercauteren, Tsoka, and Garcia-Peraza-Herrera]{che2026lemon}
Chengan Che, Chao Wang, Tom Vercauteren, Sophia Tsoka, and Luis~C Garcia-Peraza-Herrera.
\newblock Lemon: A large endoscopic monocular dataset and foundation model for perception in surgical settings.
\newblock In \emph{Proceedings of the IEEE/CVF Conference on Computer Vision and Pattern Recognition}, pp.\  42659--42669, 2026.

\bibitem[Contributors(2020{\natexlab{a}})]{mmpose}
MMPose Contributors.
\newblock Openmmlab pose estimation toolbox and benchmark.
\newblock \url{https://github.com/open-mmlab/mmpose}, 2020{\natexlab{a}}.

\bibitem[Contributors(2020{\natexlab{b}})]{mmseg}
MMSegmentation Contributors.
\newblock {MMSegmentation}: Openmmlab semantic segmentation toolbox and benchmark.
\newblock \url{https://github.com/open-mmlab/mmsegmentation}, 2020{\natexlab{b}}.

\bibitem[Da~Col et~al.(2021)Da~Col, Caccianiga, Catellani, Mariani, Ferro, Cordima, De~Momi, Ferrigno, and De~Cobelli]{da2021automating}
Tommaso Da~Col, Guido Caccianiga, Michele Catellani, Andrea Mariani, Matteo Ferro, Giovanni Cordima, Elena De~Momi, Giancarlo Ferrigno, and Ottavio De~Cobelli.
\newblock Automating endoscope motion in robotic surgery: A usability study on da vinci-assisted ex vivo neobladder reconstruction.
\newblock \emph{Frontiers in Robotics and AI}, 8:\penalty0 707704, 2021.

\bibitem[Deng et~al.(2009)Deng, Dong, Socher, Li, Li, and Fei-Fei]{deng2009imagenet}
Jia Deng, Wei Dong, Richard Socher, Li-Jia Li, Kai Li, and Li~Fei-Fei.
\newblock Imagenet: A large-scale hierarchical image database.
\newblock In \emph{2009 IEEE conference on computer vision and pattern recognition}, pp.\  248--255. Ieee, 2009.

\bibitem[Dosovitskiy et~al.(2020)Dosovitskiy, Beyer, Kolesnikov, Weissenborn, Zhai, Unterthiner, Dehghani, Minderer, Heigold, Gelly, et~al.]{visiontransformer}
Alexey Dosovitskiy, Lucas Beyer, Alexander Kolesnikov, Dirk Weissenborn, Xiaohua Zhai, Thomas Unterthiner, Mostafa Dehghani, Matthias Minderer, Georg Heigold, Sylvain Gelly, et~al.
\newblock An image is worth 16x16 words: Transformers for image recognition at scale.
\newblock \emph{arXiv preprint arXiv:2010.11929}, 2020.

\bibitem[He et~al.(2017)He, Gkioxari, Doll{\'a}r, and Girshick]{he2017mask}
Kaiming He, Georgia Gkioxari, Piotr Doll{\'a}r, and Ross Girshick.
\newblock Mask r-cnn.
\newblock In \emph{Proceedings of the IEEE international conference on computer vision}, pp.\  2961--2969, 2017.

\bibitem[He et~al.(2022)He, Chen, Xie, Li, Doll{\'a}r, and Girshick]{he2022masked}
Kaiming He, Xinlei Chen, Saining Xie, Yanghao Li, Piotr Doll{\'a}r, and Ross Girshick.
\newblock Masked autoencoders are scalable vision learners.
\newblock In \emph{Proceedings of the IEEE/CVF conference on computer vision and pattern recognition}, pp.\  16000--16009, 2022.

\bibitem[Hirsch et~al.(2023)Hirsch, Caron, Cohen, Livne, Shapiro, Golany, Goldenberg, Freedman, and Rivlin]{hirsch2023self}
Roy Hirsch, Mathilde Caron, Regev Cohen, Amir Livne, Ron Shapiro, Tomer Golany, Roman Goldenberg, Daniel Freedman, and Ehud Rivlin.
\newblock Self-supervised learning for endoscopic video analysis.
\newblock In \emph{International Conference on Medical Image Computing and Computer-Assisted Intervention}, pp.\  569--578. Springer, 2023.

\bibitem[Honarmand et~al.(2024)Honarmand, Jamal, and Mohareri]{honarmand2024vidlpro}
Mohammadmahdi Honarmand, Muhammad~Abdullah Jamal, and Omid Mohareri.
\newblock Vidlpro: A video-language pre-training framework for robotic and laparoscopic surgery.
\newblock In \emph{Advancements In Medical Foundation Models: Explainability, Robustness, Security, and Beyond}, 2024.

\bibitem[Howard \& Ruder(2018)Howard and Ruder]{howard2018universal}
Jeremy Howard and Sebastian Ruder.
\newblock Universal language model fine-tuning for text classification.
\newblock In \emph{Proceedings of the 56th Annual Meeting of the Association for Computational Linguistics (Volume 1: Long Papers)}, pp.\  328--339, 2018.

\bibitem[Jaspers et~al.(2025{\natexlab{a}})]{jaspers2025surgenet}
Tim J.~M. Jaspers et~al.
\newblock Scaling up self-supervised learning for improved surgical foundation models.
\newblock \emph{Medical Image Analysis}, 2025{\natexlab{a}}.
\newblock \doi{10.1016/j.media.2025.103690}.
\newblock In press.

\bibitem[Jaspers et~al.(2025{\natexlab{b}})Jaspers, de~Jong, Li, Kusters, Bakker, van Jaarsveld, Kuiper, van Hillegersberg, Ruurda, Brinkman, et~al.]{jaspers2025scaling}
Tim~JM Jaspers, Ronald~LPD de~Jong, Yiping Li, Carolus~HJ Kusters, Franciscus~HA Bakker, Romy~C van Jaarsveld, Gino~M Kuiper, Richard van Hillegersberg, Jelle~P Ruurda, Willem~M Brinkman, et~al.
\newblock Scaling up self-supervised learning for improved surgical foundation models.
\newblock \emph{arXiv preprint arXiv:2501.09436}, 2025{\natexlab{b}}.

\bibitem[Jin et~al.(2018)Jin, Yeung, Jopling, Krause, Azagury, Milstein, and Fei-Fei]{m2cai16}
Amy Jin, Serena Yeung, Jeffrey Jopling, Jonathan Krause, Dan Azagury, Arnold Milstein, and Li~Fei-Fei.
\newblock Tool detection and operative skill assessment in surgical videos using region-based convolutional neural networks.
\newblock In \emph{2018 IEEE winter conference on applications of computer vision (WACV)}, pp.\  691--699. IEEE, 2018.

\bibitem[Juodelyte et~al.(2023)Juodelyte, Jim{\'e}nez-S{\'a}nchez, and Cheplygina]{juodelyte2023revisiting}
Dovile Juodelyte, Amelia Jim{\'e}nez-S{\'a}nchez, and Veronika Cheplygina.
\newblock Revisiting hidden representations in transfer learning for medical imaging.
\newblock \emph{Transactions on Machine Learning Research}, 2023.

\bibitem[Kim et~al.(2024)Kim, Zhao, Schmidgall, Deguet, Kobilarov, Finn, and Krieger]{kim2024surgical}
Ji~Woong Kim, Tony~Z Zhao, Samuel Schmidgall, Anton Deguet, Marin Kobilarov, Chelsea Finn, and Axel Krieger.
\newblock Surgical robot transformer (srt): Imitation learning for surgical tasks.
\newblock \emph{arXiv preprint arXiv:2407.12998}, 2024.

\bibitem[Kim et~al.(2025)Kim, Chen, Hansen, Shi, Goldenberg, Schmidgall, Scheikl, Deguet, White, Tsai, et~al.]{kim2025srt}
Ji~Woong Kim, Juo-Tung Chen, Pascal Hansen, Lucy~Xiaoyang Shi, Antony Goldenberg, Samuel Schmidgall, Paul~Maria Scheikl, Anton Deguet, Brandon~M White, De~Ru Tsai, et~al.
\newblock Srt-h: A hierarchical framework for autonomous surgery via language-conditioned imitation learning.
\newblock \emph{Science robotics}, 10\penalty0 (104):\penalty0 eadt5254, 2025.

\bibitem[Kornblith et~al.(2019)Kornblith, Shlens, and Le]{kornblith2019better}
Simon Kornblith, Jonathon Shlens, and Quoc~V. Le.
\newblock Do better {ImageNet} models transfer better?
\newblock In \emph{CVPR}, pp.\  2661--2671, 2019.

\bibitem[Liu et~al.(2022)Liu, Mao, Wu, Feichtenhofer, Darrell, and Xie]{liu2022convnet}
Zhuang Liu, Hanzi Mao, Chao-Yuan Wu, Christoph Feichtenhofer, Trevor Darrell, and Saining Xie.
\newblock A convnet for the 2020s.
\newblock In \emph{Proceedings of the IEEE/CVF conference on computer vision and pattern recognition}, pp.\  11976--11986, 2022.

\bibitem[Loshchilov \& Hutter(2017)Loshchilov and Hutter]{adamw}
Ilya Loshchilov and Frank Hutter.
\newblock Decoupled weight decay regularization.
\newblock \emph{arXiv preprint arXiv:1711.05101}, 2017.

\bibitem[Mei et~al.(2022)Mei, Liu, Robson, Marinelli, et~al.]{mei2022radimagenet}
Xueyan Mei, Zelong Liu, Philip~M Robson, Brett Marinelli, et~al.
\newblock {RadImageNet}: An open radiologic deep learning research dataset for effective transfer learning.
\newblock \emph{Radiology: Artificial Intelligence}, 4\penalty0 (5):\penalty0 e210315, 2022.

\bibitem[Nwoye et~al.(2025)Nwoye, Elgohary, Srinivas, Zaid, Lavanchy, and Padoy]{cholectrack20}
Chinedu~Innocent Nwoye, Kareem Elgohary, Anvita Srinivas, Fauzan Zaid, Jo{\"e}l~L Lavanchy, and Nicolas Padoy.
\newblock Cholectrack20: A multi-perspective tracking dataset for surgical tools.
\newblock In \emph{Proceedings of the Computer Vision and Pattern Recognition Conference}, pp.\  8942--8952, 2025.

\bibitem[Oquab et~al.(2023)Oquab, Darcet, Moutakanni, Vo, Szafraniec, Khalidov, Fernandez, Haziza, Massa, El-Nouby, et~al.]{oquab2023dinov2}
Maxime Oquab, Timoth{\'e}e Darcet, Th{\'e}o Moutakanni, Huy Vo, Marc Szafraniec, Vasil Khalidov, Pierre Fernandez, Daniel Haziza, Francisco Massa, Alaaeldin El-Nouby, et~al.
\newblock Dinov2: Learning robust visual features without supervision.
\newblock \emph{arXiv preprint arXiv:2304.07193}, 2023.

\bibitem[Perez et~al.(2025)Perez, Nwoye, Kermani, Mohareri, and Jamal]{perez2025surglavi}
Alejandra Perez, Chinedu Nwoye, Ramtin~Raji Kermani, Omid Mohareri, and Muhammad~Abdullah Jamal.
\newblock Surglavi: Large-scale hierarchical dataset for surgical vision-language representation learning.
\newblock \emph{arXiv preprint arXiv:2509.10555}, 2025.

\bibitem[Pizzi et~al.(2022)Pizzi, Roy, Ravindra, Goyal, and Douze]{pizzi2022sscd}
Ed~Pizzi, Sreya~Dutta Roy, Sugosh~Nagavara Ravindra, Priya Goyal, and Matthijs Douze.
\newblock A self-supervised descriptor for image copy detection.
\newblock In \emph{CVPR}, 2022.

\bibitem[Psychogyios et~al.(2023)Psychogyios, Colleoni, Van~Amsterdam, Li, Huang, Li, Jia, Zou, Wang, Liu, et~al.]{psychogyios2023sar}
Dimitrios Psychogyios, Emanuele Colleoni, Beatrice Van~Amsterdam, Chih-Yang Li, Shu-Yu Huang, Yuchong Li, Fucang Jia, Baosheng Zou, Guotai Wang, Yang Liu, et~al.
\newblock Sar-rarp50: Segmentation of surgical instrumentation and action recognition on robot-assisted radical prostatectomy challenge.
\newblock \emph{arXiv preprint arXiv:2401.00496}, 2023.

\bibitem[Raghu et~al.(2019)Raghu, Zhang, Kleinberg, and Bengio]{raghu2019transfusion}
Maithra Raghu, Chiyuan Zhang, Jon Kleinberg, and Samy Bengio.
\newblock Transfusion: Understanding transfer learning for medical imaging.
\newblock In \emph{NeurIPS}, 2019.

\bibitem[Ramesh et~al.(2023)Ramesh, Srivastav, Alapatt, Yu, Murali, Sestini, Nwoye, Hamoud, Sharma, Fleurentin, et~al.]{ramesh2023dissecting}
Sanat Ramesh, Vinkle Srivastav, Deepak Alapatt, Tong Yu, Aditya Murali, Luca Sestini, Chinedu~Innocent Nwoye, Idris Hamoud, Saurav Sharma, Antoine Fleurentin, et~al.
\newblock Dissecting self-supervised learning methods for surgical computer vision.
\newblock \emph{Medical Image Analysis}, 88:\penalty0 102844, 2023.

\bibitem[Ranftl et~al.(2021)Ranftl, Bochkovskiy, and Koltun]{dpt}
Ren{\'e} Ranftl, Alexey Bochkovskiy, and Vladlen Koltun.
\newblock Vision transformers for dense prediction.
\newblock In \emph{Proceedings of the IEEE/CVF international conference on computer vision}, pp.\  12179--12188, 2021.

\bibitem[Rueckert et~al.(2025)Rueckert, Maerkl, Rauber, Klausmann, Gutbrod, Rueckert, Feussner, Wilhelm, and Palm]{phakir}
Tobias Rueckert, Raphaela Maerkl, David Rauber, Leonard Klausmann, Max Gutbrod, Daniel Rueckert, Hubertus Feussner, Dirk Wilhelm, and Christoph Palm.
\newblock Video dataset for surgical phase, keypoint, and instrument recognition in laparoscopic surgery (phakir).
\newblock \emph{arXiv preprint arXiv:2511.06549}, 2025.

\bibitem[Schmidgall et~al.(2024)Schmidgall, Kim, Jopling, and Krieger]{schmidgall2024general}
Samuel Schmidgall, Ji~Woong Kim, Jeffrey Jopling, and Axel Krieger.
\newblock General surgery vision transformer: A video pre-trained foundation model for general surgery.
\newblock \emph{arXiv preprint arXiv:2403.05949}, 2024.

\bibitem[Schmidt et~al.(2024)Schmidt, Mohareri, DiMaio, Yip, and Salcudean]{schmidt2024tracking}
Adam Schmidt, Omid Mohareri, Simon DiMaio, Michael~C Yip, and Septimiu~E Salcudean.
\newblock Tracking and mapping in medical computer vision: A review.
\newblock \emph{Medical Image Analysis}, 94:\penalty0 103131, 2024.

\bibitem[Sim{\'e}oni et~al.(2025)Sim{\'e}oni, Vo, Seitzer, Baldassarre, Oquab, Jose, Khalidov, Szafraniec, Yi, Ramamonjisoa, et~al.]{simeoni2025dinov3}
Oriane Sim{\'e}oni, Huy~V Vo, Maximilian Seitzer, Federico Baldassarre, Maxime Oquab, Cijo Jose, Vasil Khalidov, Marc Szafraniec, Seungeun Yi, Micha{\"e}l Ramamonjisoa, et~al.
\newblock Dinov3.
\newblock \emph{arXiv preprint arXiv:2508.10104}, 2025.

\bibitem[Stein et~al.(2023)Stein, Cresswell, Hosseinzadeh, Sui, Ross, Villecroze, Liu, Caterini, Taylor, and Loaiza-Ganem]{stein2023exposing}
George Stein, Jesse Cresswell, Rasa Hosseinzadeh, Yi~Sui, Brendan Ross, Valentin Villecroze, Zhaoyan Liu, Anthony~L Caterini, Eric Taylor, and Gabriel Loaiza-Ganem.
\newblock Exposing flaws of generative model evaluation metrics and their unfair treatment of diffusion models.
\newblock \emph{Advances in Neural Information Processing Systems}, 36:\penalty0 3732--3784, 2023.

\bibitem[Tian et~al.(2025)Tian, Liao, Huang, Yang, Lei, Ourselin, and Liu]{chen2025endomamba}
Qingyao Tian, Huai Liao, Xinyan Huang, Bingyu Yang, Dongdong Lei, Sebastien Ourselin, and Hongbin Liu.
\newblock Endomamba: An efficient foundation model for endoscopic videos via hierarchical pre-training.
\newblock In \emph{Medical Image Computing and Computer Assisted Intervention -- MICCAI 2025}, 2025.

\bibitem[Wang et~al.(2022)Wang, Long, Fan, and Dou]{wang2022neural}
Yuehao Wang, Yonghao Long, Siu~Hin Fan, and Qi~Dou.
\newblock Neural rendering for stereo 3d reconstruction of deformable tissues in robotic surgery.
\newblock In \emph{International conference on medical image computing and computer-assisted intervention}, pp.\  431--441. Springer, 2022.

\bibitem[Wang et~al.(2023{\natexlab{a}})Wang, Liu, Zhang, and Dou]{wang2023endofm}
Zhao Wang, Chang Liu, Shaoting Zhang, and Qi~Dou.
\newblock Foundation model for endoscopy video analysis via large-scale self-supervised pre-train.
\newblock In \emph{Medical Image Computing and Computer Assisted Intervention -- MICCAI 2023}, volume 14228 of \emph{Lecture Notes in Computer Science}, pp.\  101--111. Springer, 2023{\natexlab{a}}.
\newblock \doi{10.1007/978-3-031-43996-4_10}.

\bibitem[Wang et~al.(2023{\natexlab{b}})Wang, Liu, Zhang, and Dou]{wang2023foundation}
Zhao Wang, Chang Liu, Shaoting Zhang, and Qi~Dou.
\newblock Foundation model for endoscopy video analysis via large-scale self-supervised pre-train.
\newblock In \emph{International Conference on Medical Image Computing and Computer-Assisted Intervention}, pp.\  101--111. Springer, 2023{\natexlab{b}}.

\bibitem[Wu et~al.(2025)Wu, Schmidt, Moore, Zhou, Banks, Kazanzides, and Salcudean]{wu2025surgpose}
Zijian Wu, Adam Schmidt, Randy Moore, Haoying Zhou, Alexandre Banks, Peter Kazanzides, and Septimiu~E Salcudean.
\newblock Surgpose: a dataset for articulated robotic surgical tool pose estimation and tracking.
\newblock \emph{arXiv preprint arXiv:2502.11534}, 2025.

\bibitem[Xu et~al.(2024)Xu, Guo, Wang, Bai, and Ren]{xu2024review}
Mengya Xu, Ziqi Guo, An~Wang, Long Bai, and Hongliang Ren.
\newblock A review of 3d reconstruction techniques for deformable tissues in robotic surgery.
\newblock In \emph{International Conference on Medical Image Computing and Computer-Assisted Intervention}, pp.\  157--167. Springer, 2024.

\bibitem[Xu et~al.(2022)Xu, Zhang, Zhang, and Tao]{xu2022vitpose}
Yufei Xu, Jing Zhang, Qiming Zhang, and Dacheng Tao.
\newblock Vitpose: Simple vision transformer baselines for human pose estimation.
\newblock \emph{Advances in neural information processing systems}, 35:\penalty0 38571--38584, 2022.

\bibitem[Yang et~al.(2025)Yang, Zhou, Mayer, Huang, Chen, Wang, He, Nie, Wang, S{\"u}mer, et~al.]{yang2025large}
Shu Yang, Fengtao Zhou, Leon Mayer, Fuxiang Huang, Yiliang Chen, Yihui Wang, Sunan He, Yuxiang Nie, Xi~Wang, {\"O}mer S{\"u}mer, et~al.
\newblock Large-scale self-supervised video foundation model for intelligent surgery.
\newblock \emph{arXiv preprint arXiv:2506.02692}, 2025.

\end{thebibliography}
\bibliographystyle{tmlr}

\appendix
\section{Implementation Details}\label{app:impl-details}
In this section, we describe the implementation details of pre-training and fine-tuning the models used in our work. Due to computational constraints, we could not match the scale of prior work, e.g., training MAE for 1,600 epochs. Pretraining implementation details are outlined in Table~\ref{tab:pretrain_config} and finetuning details are outlined in Table~\ref{tab:finetune_config}. We generally use hyperparameters that are used by the original authors of each pre-training recipe. 

\begin{table}[t]
\centering
\footnotesize
\setlength{\tabcolsep}{3pt}
\renewcommand{\arraystretch}{1.1}
\caption{Pre-training configurations for in-domain baselines, all trained on the LEMON corpus. ``---'' denotes parameters not applicable to a given method.}
\label{tab:pretrain_config}
\begin{tabular}{l cc}
\toprule
\textbf{Config} & \textbf{MAE} & \textbf{DINOv2} \\
\midrule
\multicolumn{3}{l}{\textit{Optimization}} \\
Optimizer        & \multicolumn{2}{c}{AdamW} \\
Base LR          & $1\mathrm{e}{-4}$ & $1.5\mathrm{e}{-3}$ \\
Weight decay     & 0.05 & 0.04 \\
$\beta_1,\beta_2$ & 0.9, 0.95 & 0.9, 0.999 \\
Batch size       & 4096 & 1024 \\
\midrule
\multicolumn{3}{l}{\textit{Schedule}} \\
LR schedule      & \multicolumn{2}{c}{Cosine decay} \\
Warmup           & 40 ep. & 62.5k it. \\
Duration         & 400 ep. & 625k it. \\
Augmentations    & RRC & DINOv2$^{\ddagger}$ \\
\midrule
\multicolumn{3}{l}{\textit{DINOv2-specific}} \\
Prototypes              & --- & 65k \\
Crop size (G / L)       & --- & 224 / 96 \\
Num.\ crops (G / L)     & --- & 2 / 8 \\
Teacher momentum        & --- & $0.996 \!\to\! 1$ \\
\bottomrule
\end{tabular}

\end{table}
\begin{table}[t]
\centering
\footnotesize
\setlength{\tabcolsep}{6pt}
\renewcommand{\arraystretch}{1.15}
\caption{Downstream training configurations, identical for the frozen and end-to-end regimes except for the backbone learning-rate strategy. Frozen trains only the task head; end-to-end updates the full backbone.}
\label{tab:finetune_config}
\begin{tabular}{l l}
\toprule
\textbf{Config} & \textbf{Value} \\
\midrule
Optimizer            & AdamW \\
Base LR              & $1\mathrm{e}{-4}$ \\
LR schedule          & Cosine decay \\
Backbone LR strategy & Layer-wise decay (end-to-end only) \\
Weight decay         & 0.05 \\
Batch size           & 64 \\
Epochs               & 100 \\
Input resolution     & $224\times224$ \\
Augmentations        & None \\
\bottomrule
\end{tabular}
\end{table}
\section{Downstream Dataset Details}\label{app:dataset-details}
We provide dataset details of each of the downstream tasks used in this study in Table~\ref{tab:downstream_datasets}. \rev{Unless otherwise specified, we use the official splits for every dataset. For PhaKIR, the official test set is not public; we hold out training Video~13 as the test set, exclude it from every label fraction and frozen probe, use no validation split, and report the final checkpoint of each run.} \rev{We also detail the overlap check between LEMON and the evaluation sets.} 

\rev{
\subsection{Overlap between LEMON and the evaluation sets}\label{app:overlap}

LEMON is curated from publicly available surgical videos on YouTube, so a test video of one of our benchmarks could in principle also appear in the pretraining corpus. We checked all six test splits for this in two stages: a frame-level nearest-neighbour search, then a video-level test of temporal alignment.

\paragraph{Frame-level search.} We embedded every LEMON frame ($3.4$M) and every test frame (${\sim}441$k) with SSCD~\citep{pizzi2022sscd}. SSCD is a descriptor trained for image copy detection, so similarity reflects shared footage rather than a shared procedure type, which a semantic representation such as DINOv2 would also reward. We first removed uniform black or blank frames ($215$ in LEMON, $38$ in the test sets), since these match one another regardless of source. For each test frame we retrieved its ten nearest LEMON frames by cosine similarity.

\paragraph{Calibration.} We used two references for what shared footage looks like. First, adjacent frames of the same test video: on the densely sampled benchmarks (CholecTrack20, SAR-RARP50, SurgPose) their median similarity is $0.93$--$0.99$. Second, simulated copies: for $500$ test frames per benchmark we applied the edits a frame would plausibly undergo on its way into LEMON (cropping to $60$--$100\%$, rescaling, brightness and colour shifts, partial masking, and JPEG compression at quality $30$--$85$). Their median similarity to the originals is $0.76$--$0.80$.

\paragraph{Results.} The nearest LEMON frame is far less similar than either reference (Table~\ref{tab:overlap}). The median nearest-LEMON similarity is $0.44$--$0.48$ on the five in-vivo benchmarks and $0.36$ on the ex-vivo SurgPose. The maximum is at most $0.67$ on every benchmark except CholecTrack20. Its highest-scoring frames ($0.84$) are featureless, with the lens fully obscured by fluid or pressed against tissue. We inspected the closest pairs for every benchmark visually; none showed shared footage.

SSCD was not trained on surgical imagery, and its frame-level separation is imperfect: the lowest-scoring simulated copies overlap the highest-scoring unrelated frames near $0.53$--$0.55$. A frame-level threshold alone therefore cannot rule out overlap. A shared video, however, would not hide in this tail. It would contribute hundreds to thousands of frames, about half of them above the copy median, whereas no in-vivo test frame other than the featureless CholecTrack20 frames reaches $0.76$.

\paragraph{Video-level test.} To test this directly, we treated every test frame above $\tau = 0.53$ (the 1st percentile of simulated-copy similarity) as a candidate. We grouped candidates by (test video, LEMON video) pair, and for each pair with at least $10$ candidate frames ($406$ pairs) we took each test frame's best match within that LEMON video. If the footage were shared, the matched LEMON frame indices would increase with test-frame time. We flagged pairs with Spearman $\rho \geq 0.8$ across at least $5$ distinct LEMON frames. Two pairs, both in CholecTrack20, met this criterion, and both were sparse chance alignments. They had $52$ and $14$ matched frames spread over $26$ and $35$ minutes of test video, mapped to only $8$ and $5$ LEMON frames, and showed visually different content. We therefore find no evidence of video-level overlap between LEMON and any of our test sets.

\begin{table}[h]
\centering
\caption{Overlap check between LEMON and each test split (SSCD cosine similarity). ``Nearest LEMON'' is each test frame's most similar LEMON frame. ``Adjacent'' is the similarity between consecutive frames of the same test video, and ``Copy'' that between a frame and its simulated re-encoding (both medians). Candidate pairs are (test video, LEMON video) pairs with ${\geq}10$ frames above $\tau = 0.53$. $^\dagger$Sparsely sampled benchmark, so adjacent frames are seconds apart and not a near-duplicate reference. $^\ddagger$Featureless frames (lens obscured). CholecTrack20 counts all frames of the test videos, a superset of the annotated frames.}
\label{tab:overlap}
\small
\begin{tabular}{l r cc cc c c}
\toprule
& & \multicolumn{2}{c}{\textbf{Nearest LEMON}} & \multicolumn{2}{c}{\textbf{Reference}} & & \\
\cmidrule(lr){3-4}\cmidrule(lr){5-6}
\textbf{Benchmark} & \textbf{Test frames} & Median & Max & Adjacent & Copy & \textbf{Cand.\ pairs} & \textbf{Overlap} \\
\midrule
CholecInstanceSeg & 4{,}284   & 0.48 & 0.67 & 0.76$^\dagger$ & 0.80 & 5   & none \\
CholecTrack20     & 387{,}066 & 0.47 & 0.84$^\ddagger$ & 0.98 & 0.80 & 392 & none \\
m2cai16           & 563       & 0.48 & 0.58 & 0.54$^\dagger$ & 0.78 & 0   & none \\
PhaKIR            & 2{,}179   & 0.44 & 0.61 & 0.75$^\dagger$ & 0.76 & 0   & none \\
SAR-RARP50        & 32{,}473  & 0.46 & 0.59 & 0.93 & 0.79 & 9   & none \\
SurgPose          & 14{,}014  & 0.36 & 0.47 & 0.99 & 0.77 & 0   & none \\
\bottomrule
\end{tabular}
\end{table}
}

\begin{table}[t]
\centering
\footnotesize
\setlength{\tabcolsep}{3pt}
\renewcommand{\arraystretch}{1.2}
\caption{Downstream evaluation datasets used in this work. ``In/Ex'' denotes \emph{in-vivo} versus \emph{ex-vivo}. ``Cls.'' is the number of label categories used in this work. Lap.\ = laparoscopy; RARP = robot-assisted radical prostatectomy.}
\label{tab:downstream_datasets}
\begin{tabular}{l l l l c c l}
\toprule
\textbf{Dataset} & \textbf{Task} & \textbf{Procedure} & \textbf{Modality} & \textbf{In/Ex} & \textbf{Cls.} & \textbf{Size} \\
\midrule
CholecTrack20     & Detection        & Cholecystectomy       & Manual lap.\ & In & 7  & 20 vid.\ / ${\sim}35$k fr.\ \\
m2cai16           & Detection        & Cholecystectomy       & Manual lap.\ & In & 7  & ${\sim}2.5$k fr.\ \\
SurgPose          & Pose est.\       & Ex-vivo (dVRK)        & Robotic      & Ex & 14 & 30 traj.\ / ${\sim}120$k inst.\ \\
PhaKIR            & Pose est.\       & Cholecystectomy       & Manual lap.\ & In & 3 & ${\sim}19$k fr.\ \\
CholecInstanceSeg & Instrument seg.\ & Cholecystectomy       & Manual lap.\ & In & 7  & 41{,}933 fr.\ / 85 proc.\ \\
SAR-RARP50        & Instrument seg.\ & RARP                  & Robotic      & In & 9  & 50 vid.\ / ${\sim}16$k fr.\ \\
\bottomrule
\end{tabular}
\\[3pt]
\end{table}

\section{When freezing fails: the weakest frozen features, on the harder benchmark}
\label{app:freeze-partition}

\begin{takeaway}{When freezing fails, it is the weakest frozen features that
fail, and only on the harder benchmark.}
On CholecInstanceSeg the freeze/finetune \rev{outcome is separated} by frozen
feature quality with no overlap\rev{\ in our seven backbones}. The same weak backbones stop preferring
finetuning on the easier SAR-RARP50, where a capable decoder suffices.
\end{takeaway}

\noindent
On CholecInstanceSeg the ordering in Table~\ref{tab:dpt} is not incidental.
Every backbone whose frozen$+$DPT score exceeds $70$ mIoU (linear-probe range
$48.0$--$58.2$) is clearly better off frozen, winning by $+5$ to $+13$ points.
The three backbones below $67$ mIoU frozen$+$DPT instead prefer
finetuning\rev{, clearly so for LeJEPA\,(LEMON) ($-9.6$), while for MAE\,(IN-1k) and
LeJEPA\,(IN-1k) the margins are within or near the run-to-run band ($-1.0$ and $-1.7$)}. Where the pretrained
representation already supports the task, gradient updates to the backbone \rev{tend to}
degrade it under limited supervision. Where it does not, adaptation
becomes the safer route, though for MAE\,(IN-1k) the two options are nearly
equivalent ($66.3$ frozen$+$DPT versus $67.3$ finetuned).

\noindent
On SAR-RARP50 this partition softens. Freezing wins for six of seven
backbones, including the weak MAE\,(IN-1k) and LeJEPA\,(LEMON)\rev{\ (both by margins within the run-to-run band)}, and only
LeJEPA\,(IN-1k) still prefers finetuning. The consistent reading across both
benchmarks is that freezing is the safer default whenever frozen features are
strong, and that finetuning becomes necessary only for the weakest features on
the more demanding task.

\noindent
One further observation concerns MAE\,(IN-1k). Its poor linear-probe score does
\emph{not} indicate genuinely weak dense features. A high-capacity DPT decoder
recovers them on both segmentation benchmarks, reaching $66.3$ mIoU on
CholecInstanceSeg and $74.0$ on SAR-RARP50, close to its finetuned scores of
$67.3$ and $73.0$. The features are therefore informative but not
\emph{linearly} accessible: the linear probe understates them, and a real
decoder closes almost all of the apparent gap to finetuning. This is a caution
about evaluation protocol rather than a property of MAE. A frozen backbone that
looks weak under a linear probe may be competitive once paired with an adequate
decoder.


\begin{takeaway}{A possible explanation for the split-strategy collapse.}
Where frozen features are weak, pinning the backbone at a near-frozen learning
rate caps performance near the frozen ceiling. Layer-wise decay survives
because it never starves the backbone.
\end{takeaway}

\noindent
PhaKIR has the weakest frozen features in our study (Table~\ref{tab:main}). The
split configuration (backbone effectively frozen at $10^{-6}$, head trained at
$10^{-4}$) therefore approximates training a head on near-frozen features, and
it lands near that weak frozen ceiling. Both other strategies let the backbone
move and adapt. That layer-wise decay does \emph{not} collapse, despite also
down-weighting backbone updates, is the tell: it still grants later blocks a
usable learning rate.

\noindent
This \rev{mirrors} the freeze-versus-finetune \rev{pattern}
(Sec.~\ref{sec:head-capacity}), viewed from the finetuning side. Strong frozen
features invite gentle backbone updates, while weak frozen features demand
substantial ones. It suggests why layer-wise decay, which interpolates between
the two extremes rather than committing to either, \rev{was the robust choice in our comparison}.

\section{End-to-end data efficiency}
\label{app:dataeff-e2e}

\begin{figure}[t]
\centering
\begin{tikzpicture}
\pgfplotsset{
  depanel/.style={
    width=5.6cm, height=5.0cm,
    xmin=18, xmax=107,
    xtick={25,50,75,100},
    tick align=outside,
    tick label style={font=\footnotesize},
    label style={font=\small},
    title style={font=\small, yshift=-1pt},
    xmajorgrids, ymajorgrids,
    grid style={gray!20, line width=0.4pt},
    axis line style={gray!55, line width=0.5pt},
    xtick pos=bottom, ytick pos=left,
    line width=1.0pt,
    mark size=1.6pt,
  },
  dinov2lemon/.style={color=blue!60!black!85},
  maelemon/.style={color=green!55!black!85},
  lejepalemon/.style={color=violet!70!black},
  dinov3lvd/.style={color=orange!80!black!90, dashed},
  maein1k/.style={color=green!55!black!85, dashed},
}
\tikzset{spreadlab/.style={font=\scriptsize, text=black!65, anchor=north west, inner sep=2pt}}

\begin{axis}[depanel, name=e1,
  title={CholecTrack20 (detection, mAP)},
  ylabel={end-to-end performance},
  ymin=23, ymax=50,
]
  \addplot[dinov3lvd]   coordinates {(25,35.1)(50,39.7)(75,43.6)(100,46.1)};
  \addplot[dinov2lemon] coordinates {(25,34.8)(50,38.5)(75,40.2)(100,41.8)};
  \addplot[maelemon]    coordinates {(25,34.1)(50,37.7)(75,39.8)(100,41.7)};
  \addplot[maein1k]     coordinates {(25,29.9)(50,32.2)(75,35.3)(100,40.7)};
  \addplot[lejepalemon] coordinates {(25,25.1)(50,26.8)(75,30.1)(100,30.6)};
  \node[spreadlab] at (rel axis cs:0,1) {spread $10.0\!\rightarrow\!15.5$};
\end{axis}

\begin{axis}[depanel, name=e2,
  at={($(e1.east)+(0.9cm,0)$)}, anchor=west,
  title={PhaKIR (pose, mAP)},
  xlabel={fraction of downstream labels (\%)},
  ymin=25, ymax=49,
]
  \addplot[maein1k]     coordinates {(25,37.6)(50,40.8)(75,43.3)(100,45.5)};
  \addplot[dinov3lvd]   coordinates {(25,36.1)(50,38.9)(75,40.4)(100,44.3)};
  \addplot[maelemon]    coordinates {(25,39.2)(50,42.4)(75,42.4)(100,44.2)};
  \addplot[dinov2lemon] coordinates {(25,29.5)(50,31.8)(75,35.8)(100,39.7)};
  \addplot[lejepalemon] coordinates {(25,27.1)(50,33.5)(75,35.5)(100,37.8)};
  \node[spreadlab] at (rel axis cs:0,1) {spread $12.1\!\rightarrow\!7.7$};
\end{axis}

\begin{axis}[depanel, name=e3,
  at={($(e2.east)+(0.9cm,0)$)}, anchor=west,
  title={SAR-RARP50 (segmentation, mIoU)},
  ymin=62, ymax=77,
]
  \addplot[dinov3lvd]   coordinates {(25,72.1)(50,74.3)(75,74.1)(100,74.8)};
  \addplot[dinov2lemon] coordinates {(25,74.4)(50,73.6)(75,74.8)(100,74.4)};
  \addplot[maein1k]     coordinates {(25,67.0)(50,70.2)(75,71.8)(100,73.0)};
  \addplot[maelemon]    coordinates {(25,63.4)(50,67.3)(75,69.4)(100,73.0)};
  \addplot[lejepalemon] coordinates {(25,66.0)(50,69.1)(75,70.5)(100,72.1)};
  \node[spreadlab] at (rel axis cs:0,1) {spread $11.0\!\rightarrow\!2.7$};
\end{axis}

\node[anchor=north, font=\footnotesize]
  at ($(e1.south west)!0.5!(e3.south east)+(0,-1.35cm)$) {
  \begin{tikzpicture}[baseline]
    \def\sw{0.5}
    \tikzset{lg/.style={line width=1.0pt}}
    \draw[lg, blue!60!black!85]        (0,0)--(\sw,0);
      \node[anchor=west] at (\sw,0) {DINOv2 (LEMON)};
    \draw[lg, green!55!black!85]       (3.5,0)--(3.5+\sw,0);
      \node[anchor=west] at (3.5+\sw,0) {MAE (LEMON)};
    \draw[lg, violet!70!black]         (6.6,0)--(6.6+\sw,0);
      \node[anchor=west] at (6.6+\sw,0) {LeJEPA (LEMON)};
    \draw[lg, orange!80!black!90, dashed] (0,-0.5)--(\sw,-0.5);
      \node[anchor=west] at (\sw,-0.5) {DINOv3 (LVD)};
    \draw[lg, green!55!black!85, dashed]  (3.5,-0.5)--(3.5+\sw,-0.5);
      \node[anchor=west] at (3.5+\sw,-0.5) {MAE (IN-1k)};
  \end{tikzpicture}
};
\end{tikzpicture}
\caption{End-to-end data efficiency across the three task families. Each panel
plots performance against label budget, with the backbone-spread (best minus
worst) at $25\%$ and $100\%$ annotated. Color encodes
model family; solid lines denote surgical (LEMON) pretraining, dashed lines
natural-image pretraining.}
\label{fig:dataeff-e2e}
\end{figure}
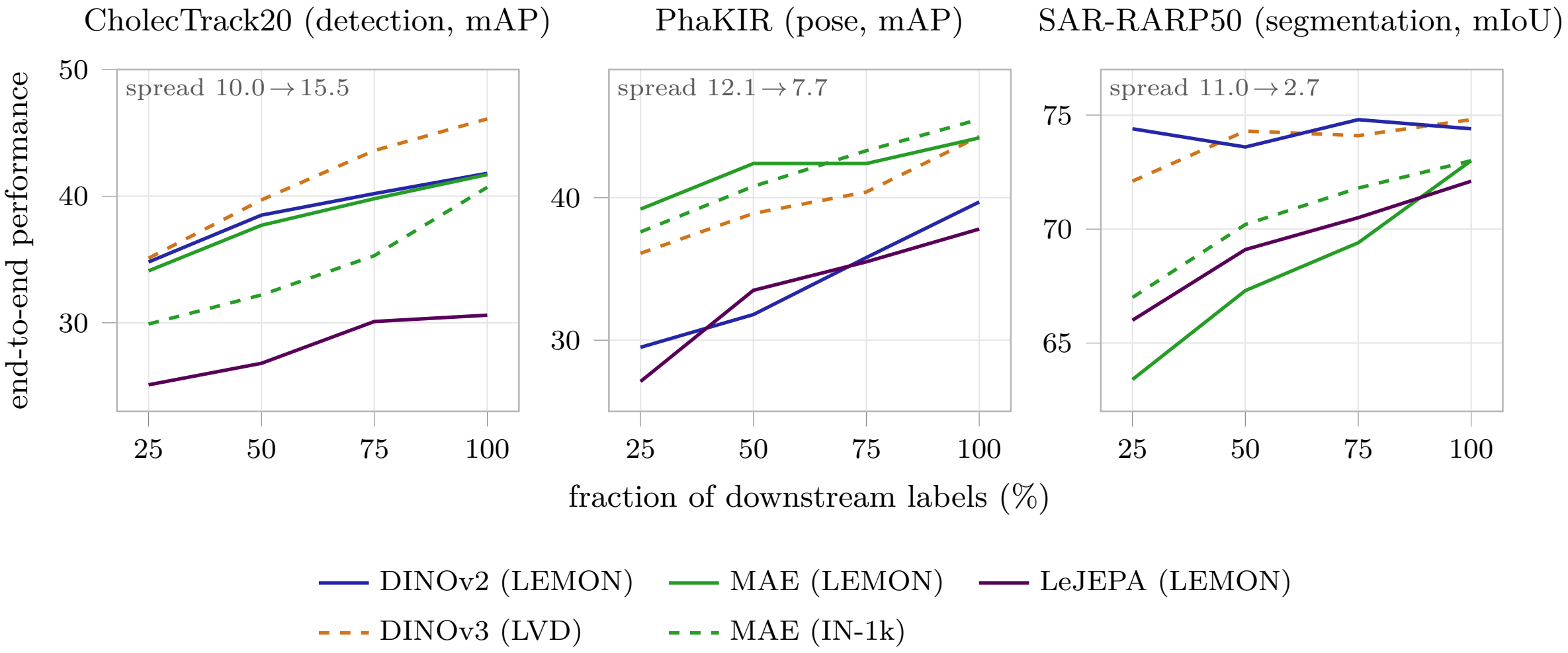

The frozen curves of Sec.~\ref{sec:data-eff-frozen} measure the value of
pretraining when the backbone is held fixed. Finetuning changes the picture,
because the backbone can now use the downstream labels to adapt. We therefore
repeat the sweep end-to-end, training the full model on $25/50/75/100\%$ of
labels (Table~\ref{tab:dataeff-e2e}, Fig.~\ref{fig:dataeff-e2e}).

\begin{table}[t]
\centering
\caption{End-to-end data efficiency. Performance at $25/50/75/100\%$ of
downstream labels, with backbone and head trained jointly. Detection and pose
in mAP, segmentation in mIoU. \rev{The $100\%$ column reports the runs of Table~\ref{tab:main}. CholecTrack20 at $100\%$ was also re-run as part of this sweep; the differences between runs are used to estimate the detection run-to-run band (Sec.~\ref{sec:protocols}).}}
\label{tab:dataeff-e2e}
\small
\begin{tabular}{l l cccc}
\toprule
\textbf{Benchmark} & \textbf{Backbone} & 25\% & 50\% & 75\% & 100\% \\
\midrule
\multirow{5}{*}{CholecTrack20}
 & DINOv3 (LVD)   & 35.1 & 39.7 & 43.6 & 46.1 \\
 & DINOv2 (LEMON) & 34.8 & 38.5 & 40.2 & 41.8 \\
 & MAE (LEMON)    & 34.1 & 37.7 & 39.8 & 41.7 \\
 & MAE (IN-1k)    & 29.9 & 32.2 & 35.3 & 40.7 \\
 & LeJEPA (LEMON) & 25.1 & 26.8 & 30.1 & 30.6 \\
\midrule
\multirow{5}{*}{PhaKIR}
 & MAE (IN-1k)    & 37.6 & 40.8 & 43.3 & 45.5 \\
 & DINOv3 (LVD)   & 36.1 & 38.9 & 40.4 & 44.3 \\
 & MAE (LEMON)    & 39.2 & 42.4 & 42.4 & 44.2 \\
 & DINOv2 (LEMON) & 29.5 & 31.8 & 35.8 & 39.7 \\
 & LeJEPA (LEMON) & 27.1 & 33.5 & 35.5 & 37.8 \\
\midrule
\multirow{5}{*}{SAR-RARP50}
 & DINOv3 (LVD)   & 72.1 & 74.3 & 74.1 & 74.8 \\
 & DINOv2 (LEMON) & 74.4 & 73.6 & 74.8 & 74.4 \\
 & MAE (IN-1k)    & 67.0 & 70.2 & 71.8 & 73.0 \\
 & MAE (LEMON)    & 63.4 & 67.3 & 69.4 & 73.0 \\
 & LeJEPA (LEMON) & 66.0 & 69.1 & 70.5 & 72.1 \\
\bottomrule
\end{tabular}
\end{table}

\begin{table}[t]
\centering
\caption{Backbone spread (best minus worst) at $25\%$ and $100\%$ of labels,
in each regime. Finetuning compresses the spread only on SAR-RARP50. On the
other two benchmarks the final spread is comparable between regimes, or
\rev{wider} under finetuning.}
\label{tab:spread}
\small
\begin{tabular}{l cc cc}
\toprule
& \multicolumn{2}{c}{\textbf{Frozen}} & \multicolumn{2}{c}{\textbf{End-to-end}} \\
\cmidrule(lr){2-3}\cmidrule(lr){4-5}
\textbf{Benchmark} & 25\% & 100\% & 25\% & 100\% \\
\midrule
CholecTrack20 & 14.1 & 13.6 & 10.0 & 15.5 \\
PhaKIR        & 10.8 &  7.8 & 12.1 &  \rev{7.7} \\
SAR-RARP50    & 23.0 & 21.8 & 11.0 & \textbf{2.7} \\
\bottomrule
\end{tabular}
\end{table}

\begin{takeaway}{End-to-end finetuning compresses backbone differences only
where the task approaches a performance ceiling.}
On SAR-RARP50 the end-to-end spread collapses from $11.0$ at $25\%$ of labels
to $2.7$ at $100\%$, while the frozen spread stays near $22$. On PhaKIR and
CholecTrack20 no such collapse occurs: the final end-to-end spread (\rev{$7.7$} and
\rev{$15.5$}) is comparable to, or wider than, the frozen spread ($7.8$ and
\rev{$13.6$}).
\end{takeaway}

\noindent
Finetuning raises absolute performance on every benchmark, but it does not
uniformly equalize backbones. Table~\ref{tab:spread} makes the distinction
explicit. SAR-RARP50 is the one clean case of convergence. DINOv2\,(LEMON) is
already saturated at $25\%$ of labels ($74.4$, then $73.6/74.8/74.4$, a
$1.2$-point band that also serves as an informal noise floor), and by $100\%$
the weakest and strongest backbones sit within $2.7$ points. Here the frozen
advantage of in-domain pretraining becomes an advantage in \emph{arrival speed}
rather than in final performance: MAE\,(LEMON) reaches $73.0$ starting from
$63.4$, while MAE\,(IN-1k) reaches the same $73.0$ starting from $67.0$.

\noindent
The other two benchmarks behave differently, and the difference is
informative. On PhaKIR every backbone climbs steeply and is still rising at
$100\%$ (gains of $+5$ to $+11$ mAP across the budget), so the task is far from
any ceiling and finetuning has not equalized the backbones. On CholecTrack20
the spread actually \emph{widens} with more labels ($10.0\!\to\!\rev{15.5}$), because
the stronger backbones convert additional annotation into gains faster than the
weaker ones. The unifying statement is conditional: end-to-end finetuning
erodes the frozen feature gap in proportion to how close the task is to a
saturable ceiling, and where that ceiling is far off, backbone quality
continues to matter even with full labels and full adaptation.

\noindent
\rev{Comparing the two regimes cell by cell, MAE\,(LEMON) frozen scores above its own end-to-end counterpart at every label budget on CholecTrack20 ($+3.0$, $+2.8$, $+1.7$, $+0.8$ at $25/50/75/100\%$). Only the two smallest budgets exceed the $\pm\detband$ mAP detection band, so we read this as weak evidence that freezing is competitive for this backbone at low label budgets.} Every other backbone prefers finetuning on this benchmark, and
by wide margins for DINOv3\,(LVD) (\rev{$-8.4$} to $-10.6$), which is consistent with
the frozen$+$decoder analysis of Sec.~\ref{sec:head-capacity}: backbones whose
frozen features are already strong for the task gain least from adaptation.

\section{Continued pretraining at a reduced step budget}
\label{app:true-epoch}

The continued-pretraining results in Sec.~\ref{sec:continued} hold the number of gradient steps fixed at $39{,}050$ across all runs, so that only the initialization and the adaptation corpus vary. Because the $100$k subset is $34\times$ smaller than the full corpus, this means each subset image is revisited roughly $1{,}600$ times. It is natural to ask whether the benefit comes from the data or from the repetition. We therefore repeat the subset run at a \emph{true-epoch} budget, in which one epoch is a single pass over the $100$k images, giving $50$ epochs in $\sim\!1{,}250$ iterations rather than $39{,}050$.

\begin{table}[t]
\centering
\caption{Continued pretraining from MAE\,(IN-1k) on the $100$k subset, at two step budgets. Linear-probe mIoU at the final checkpoint. At the reduced budget the model does not move from its starting point on either benchmark.}
\label{tab:true-epoch}
\small
\begin{tabular}{l r cc}
\toprule
Adaptation budget & Iterations & CholecInstanceSeg & SAR-RARP50 \\
\midrule
none (off-the-shelf)              & $0$        & 43.0 & 56.0 \\
$50$ true epochs over $100$k      & $1{,}250$  & 42.8 & 56.0 \\
$50\times781$ iterations          & $39{,}050$ & \textbf{53.4} & 56.1 \\
\bottomrule
\end{tabular}
\end{table}

At the reduced budget the model is unchanged: $42.8$ on CholecInstanceSeg against a $43.0$ starting point, and $56.0$ on SAR-RARP50 against $56.0$. The gain reported in Sec.~\ref{sec:continued} therefore requires the full step budget, and is not obtained simply by exposing the model to in-domain images. This does not weaken the practical claim, since $100$k unlabeled images remain far cheaper to obtain than $3.4$M, but it does change how a practitioner should budget the run. The saving is in data collection, not in compute, and a $100$k adaptation set should be trained for the same number of gradient steps as a full-corpus run rather than the same number of epochs.

We note that this control also explains why the mismatched case in Sec.~\ref{sec:continued} is neutral rather than harmful. On SAR-RARP50 the subset produces no movement at either budget, which is consistent with an adaptation corpus that carries little signal for that target, rather than one that actively degrades the representation.

\section{Continued-pretraining trajectories}
\label{app:continued-traj}

Sec.~\ref{sec:continued} reports the final checkpoint of each adaptation run, which is the number a practitioner would actually deploy. The trajectories leading to those numbers are informative in their own right, so we plot them here. Five configurations are shown, crossing the initialization (an off-the-shelf MAE\,(IN-1k) checkpoint versus random initialization) with the adaptation corpus (the full $3.4$M images versus a randomly sampled $100$k subset), plus one reduced-budget control. Four of the five use $781$ iterations per epoch, which is one epoch over the full corpus as defined in Sec.~\ref{sec:data}, so an epoch is directly comparable across them. The exception is the reduced-budget control, where an epoch is a single pass over the $100$k subset and therefore roughly $24$ iterations, about $32\times$ less compute per epoch than the others.

\begin{figure}[t]
\centering
\includegraphics[width=\textwidth]{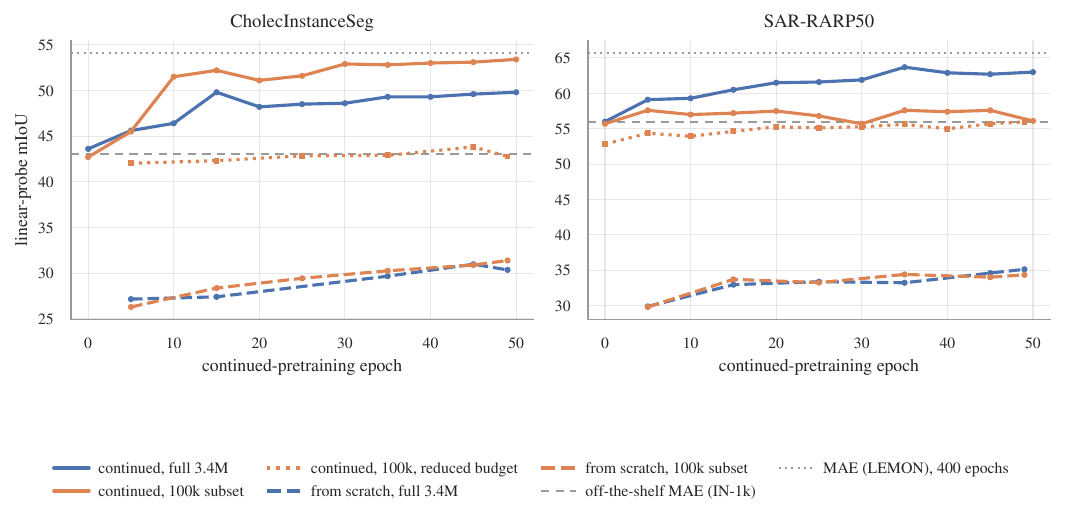}
\caption{Linear-probe mIoU against continued-pretraining epoch, for both downstream procedures. Colour denotes the adaptation corpus and line style the configuration. The horizontal references mark the off-the-shelf starting point and a specialist trained from scratch for $400$ epochs. Note that an epoch is $781$ iterations for every curve except the reduced-budget control, where it is roughly $24$.}
\label{fig:continued}
\end{figure}

The largest separation in the figure is not between corpora but between initializations. Both from-scratch runs sit $20$ to $30$ mIoU below every run that starts from the public checkpoint, and they remain below even the unadapted baseline for the whole $50$ epochs. They are still climbing at the end, so this is undertraining rather than failure, and the specialist reference shows where from-scratch eventually arrives given $8\times$ the gradient steps. At the budget studied here, however, the choice of initialization dominates every other factor in the experiment.

The two from-scratch curves are also nearly indistinguishable from one another on both benchmarks, despite one drawing from $3.4$M unique images and the other from the same $100$k images repeated. At matched compute and from random initialization, corpus size makes no measurable difference. Whatever the adaptation corpus contributes only becomes visible once the model starts from features that are already useful.

The reduced-budget control makes the compute dependence explicit. Adapting on the $100$k subset for $50$ true epochs, roughly $1{,}250$ iterations, leaves the model where it started on both benchmarks. The curve is flat against the off-the-shelf reference throughout. The same data at $39{,}050$ iterations produces the $+10.4$ mIoU gain on CholecInstanceSeg reported in the main text. The saving from a small adaptation set is therefore in data collection, not in compute.

Finally, the trajectories show that the divergence between the two continued-pretraining runs is established early and then persists. On CholecInstanceSeg the $100$k subset overtakes the full corpus by epoch $10$ and holds a lead of three to four points thereafter. On SAR-RARP50 the subset is flat from the first checkpoint while the full corpus climbs steadily, and the two never converge. Neither curve is still moving appreciably at epoch $50$, so the final-checkpoint comparison in Table~\ref{tab:continued} is not an artifact of stopping at an arbitrary point.
\definecolor{cLemon}{HTML}{1B7837}   
\definecolor{cIn1k}{HTML}{2166AC}    
\definecolor{cMix}{HTML}{B2182B}     

\section{LeJEPA Implementation Details and Pretraining Corpus Mixture Experiments}
\label{app:lejepa}

\subsection{Implementation details}
\label{app:lejepa-impl}

We pretrain all LeJEPA backbones with a single objective that follows the reference
formulation of \citet{balestriero2025lejepa} closely. For a batch of $N$ images, each
rendered into $V$ views and encoded to projections $z \in \mathbb{R}^{V \times N \times D}$,
the loss is
\begin{equation}
\mathcal{L} \;=\; \lambda\,\mathcal{L}_{\text{SIGReg}}(z) \;+\; (1-\lambda)\,\mathcal{L}_{\text{inv}}(z),
\qquad
\mathcal{L}_{\text{inv}} \;=\; \big\| \bar{z}_{g} - z \big\|_2^2 ,
\label{eq:lejepa-loss}
\end{equation}
where $\bar{z}_{g}$ is the centroid of the global-view projections (paper Eq.~7) and
$\lambda$ is the single SIGReg trade-off parameter. We use the uniform multi-view regime
with $V{=}8$ views, so every view is global and $\bar{z}_g$ reduces to the mean over all
eight views. The SIGReg term is the Sketched Isotropic Gaussian Regularization of
\citet{balestriero2025lejepa}: we use the \texttt{lejepa} package's
\texttt{SlicingUnivariateTest} with the Epps--Pulley univariate statistic, 1000 random
slices and 17 quadrature knots, evaluated in \texttt{fp32} for numerical stability. We keep
$\lambda{=}0.05$, so the invariance term carries the bulk of the objective and SIGReg acts
purely as the anti-collapse regularizer.

Consistent with the heuristic-free design of \citet{balestriero2025lejepa}, we use no
teacher--student network, no EMA target, no stop-gradient, no predictor, and no gradient
clipping. The encoder is a ViT-B/16 (\texttt{vit\_base\_patch16\_224}) from \texttt{timm}
with a two-layer MLP projector (hidden width 2048, output dimension 128). Optimization uses
AdamW with $\beta{=}(0.9, 0.95)$, base learning rate 5e-4, and weight decay
0.05, with weight decay disabled on all one-dimensional parameters (biases and
normalization scales). The schedule is a linear warmup of 10 epochs (start factor
0.01) followed by cosine decay to $\text{lr}/1000$, stepped every iteration. We train
in \texttt{bf16} autocast without a gradient scaler. Each run is 100 epochs of 781
iterations with a batch of 256 images per step ($256 \times 8$ view-images per step on a
single GPU) at $224{\times}224$ resolution, with ImageNet channel statistics for input
normalization.

Our configuration departs from the reference in three minor ways. First, we use a uniform
8-view scheme rather than the DINO-style multi-crop used in the public repository. Second,
we run on a single GPU per model. Third, we adopt a 100-epoch budget, which matches the
main ImageNet-1k schedule reported by \citet{balestriero2025lejepa}. The SIGReg
configuration (17 knots, 1000 slices) matches the reference minimal example (17 knots, 1024
slices) up to the number of slices.

\subsection{Pretraining corpus mixture experiments}
\label{app:lejepa-corpus}

We pretrain three LeJEPA ViT-B/16 backbones that differ only in the pretraining corpus:
(i) ImageNet-1k (IN-1k), (ii) LEMON, our surgical corpus of 3.4M frames
\citep{che2026lemon}, and (iii) a 1:2.5 IN-1k:LEMON mixture, i.e. a natural-image fraction
of $f_{\text{natural}}{=}0.286$. \rev{The mixture contains ${\approx}0.91$M ImageNet-1k and ${\approx}2.29$M LEMON images (${\approx}3.2$M in total, close to LEMON's $3.4$M), and all three runs are step-matched (App.~\ref{app:lejepa-impl}).} All other hyperparameters are held at the values in
Section~\ref{app:lejepa-impl}. Table~\ref{tab:lejepa-loss} reports the pretraining loss of
each run. As expected, absolute loss is not comparable across corpora: IN-1k reaches the
lowest values simply because natural images are easier to fit under this objective, while
the surgical LEMON run plateaus higher.

\begin{table}[t]
\centering
\caption{LeJEPA pretraining loss (Eq.~\ref{eq:lejepa-loss}) at five checkpoints. Loss
magnitudes are corpus-specific and are not directly comparable across rows.}
\label{tab:lejepa-loss}
\begin{tabular}{lccccc}
\toprule
Pretraining corpus & Ep.~20 & Ep.~40 & Ep.~60 & Ep.~80 & Ep.~100 \\
\midrule
LEMON            & 0.2097 & 0.1748 & 0.1552 & 0.1416 & 0.1370 \\
IN-1k            & 0.1174 & 0.0868 & 0.0730 & 0.0605 & 0.0598 \\
Mixture (1:2.5)  & 0.1776 & 0.1454 & 0.1282 & 0.1176 & 0.1147 \\
\bottomrule
\end{tabular}
\end{table}

We evaluate each pretrained checkpoint on four surgical benchmarks, each under a frozen and
an end-to-end (E2E) regime: CholecInstanceSeg and SAR-RARP50 segmentation (linear probe vs.
DPT-head finetuning, mIoU), and SurgPose and PhaKIR pose estimation (frozen backbone vs.
E2E, both with a ViTPose head, mAP). Following the label-free model-selection result of
\citet{balestriero2025lejepa} (their Figure~1), we ask whether the pretraining loss tracks
downstream quality. To compare across metrics on a common scale, we min-max normalize each
of the eight task metrics across all checkpoints and average them into a single
mean-normalized downstream score per checkpoint.

\begin{figure}[t]
\centering
\begin{subfigure}{0.52\textwidth}
\centering
\resizebox{\textwidth}{!}{%
\begin{tikzpicture}
\begin{axis}[
    name=lossaxis, width=\textwidth, height=5.4cm,
    axis y line*=left, axis x line*=bottom,
    xlabel={Pretraining epoch}, ylabel={Pretraining loss},
    xtick={20,40,60,80,100}, xmin=12, xmax=108,
    ymin=0.04, ymax=0.22, tick align=outside,
    legend style={at={(0.5,-0.30)}, anchor=north, legend columns=3,
                  /tikz/every even column/.append style={column sep=1em},
                  font=\scriptsize, draw=none},
    legend cell align=left,
]
\addplot[cLemon, thick, mark=*, mark size=1.3pt] coordinates
  {(20,0.2097)(40,0.1748)(60,0.1552)(80,0.1416)(100,0.1370)};
\addlegendentry{LEMON}
\addplot[cIn1k, thick, mark=*, mark size=1.3pt] coordinates
  {(20,0.1174)(40,0.0868)(60,0.0730)(80,0.0605)(100,0.0598)};
\addlegendentry{IN-1k}
\addplot[cMix, thick, mark=*, mark size=1.3pt] coordinates
  {(20,0.1776)(40,0.1454)(60,0.1282)(80,0.1176)(100,0.1147)};
\addlegendentry{Mixture}
\end{axis}
\begin{axis}[
    width=\textwidth, height=5.4cm, at={(lossaxis.south east)}, anchor=south east,
    axis y line*=right, axis x line=none,
    ylabel={Mean normalized downstream}, ylabel near ticks,
    xmin=12, xmax=108, ymin=0.05, ymax=0.95,
]
\addplot[cLemon, thick, dashed, mark=square, mark size=1.3pt] coordinates
  {(20,0.2049)(40,0.4964)(60,0.6677)(80,0.7202)(100,0.6516)};
\addplot[cIn1k, thick, dashed, mark=square, mark size=1.3pt] coordinates
  {(20,0.3923)(40,0.6768)(60,0.6930)(80,0.8428)(100,0.6070)};
\addplot[cMix, thick, dashed, mark=square, mark size=1.3pt] coordinates
  {(20,0.1668)(40,0.4440)(60,0.6489)(80,0.7538)(100,0.8258)};
\end{axis}
\end{tikzpicture}%
}
\caption{Solid: pretraining loss (left axis). Dashed: mean normalized downstream (right
axis). Within each corpus, loss falls and downstream rises over training.}
\label{fig:lejepa-a}
\end{subfigure}
\hfill
\begin{subfigure}{0.44\textwidth}
\centering
\begin{tikzpicture}
\begin{axis}[
    width=\textwidth, height=5.4cm,
    xlabel={Pretraining loss}, ylabel={Mean normalized downstream},
    xmin=0.045, xmax=0.225, ymin=0.10, ymax=0.90,
    tick align=outside,
    legend style={at={(0.98,0.02)}, anchor=south east, font=\scriptsize,
                  draw=none, fill=white, fill opacity=0.7, text opacity=1},
    legend cell align=left,
]
\addplot[black, dashed, thick, forget plot] coordinates {(0.055,0.8127)(0.215,0.3065)};
\addplot[only marks, cLemon, mark=*, mark size=1.6pt] coordinates
  {(0.2097,0.2049)(0.1748,0.4964)(0.1552,0.6677)(0.1416,0.7202)(0.1370,0.6516)};
\addlegendentry{LEMON}
\addplot[only marks, cIn1k, mark=triangle*, mark size=1.9pt] coordinates
  {(0.1174,0.3923)(0.0868,0.6768)(0.0730,0.6930)(0.0605,0.8428)(0.0598,0.6070)};
\addlegendentry{IN-1k}
\addplot[only marks, cMix, mark=square*, mark size=1.5pt] coordinates
  {(0.1776,0.1668)(0.1454,0.4440)(0.1282,0.6489)(0.1176,0.7538)(0.1147,0.8258)};
\addlegendentry{Mixture}
\node[anchor=north west, font=\scriptsize] at (axis cs:0.125,0.88)
  {$\rho_{s}=-0.58,\; r=-0.68$};
\end{axis}
\end{tikzpicture}
\caption{Pooled over all 15 checkpoints, lower pretraining loss predicts higher downstream
performance (Spearman $\rho_s$, Pearson $r$).}
\label{fig:lejepa-b}
\end{subfigure}
\caption{Pretraining loss is a moderate label-free proxy for downstream quality, echoing
Figure~1 of \citet{balestriero2025lejepa}. \subref{fig:lejepa-a} loss and mean-normalized
downstream over training; \subref{fig:lejepa-b} the same points as a loss-vs-downstream
scatter with an ordinary-least-squares fit.}
\label{fig:lejepa-corpus}
\end{figure}

The relationship is present but imperfect, consistent with a ``somewhat correlated'' signal
rather than the near-perfect correlation reported on ImageNet-1k by
\citet{balestriero2025lejepa}. Pooled over the 15 checkpoints, the mean-normalized
downstream score correlates with pretraining loss at Spearman $\rho_s{=}-0.58$
($p{=}0.02$) and Pearson $r{=}-0.68$ (Figure~\ref{fig:lejepa-b}). The trend is cleaner
within a single corpus over training, where loss and downstream move in near-lockstep
(Figure~\ref{fig:lejepa-a}; within-corpus $\rho_s$ of $-1.00$ for Mixture and $-0.70$ for
LEMON; IN-1k is weaker at $-0.40$, pulled down by two late-checkpoint finetuning collapses).

Table~\ref{tab:lejepa-downstream} reports the \rev{final-checkpoint (epoch $100$)} result for each task together
with the per-task Spearman correlation between pretraining loss and the raw metric. Two
patterns stand out. First, most tasks follow the expected direction: the pose benchmarks
and the E2E segmentation runs all show a clear negative loss-to-performance correlation
(strongest for PhaKIR E2E at $-0.90$). Second, the two frozen linear-probe segmentation
settings are the exception. There, the domain-matched Mixture and LEMON backbones win
despite their higher pretraining loss, and the loss ordering is uninformative or even
reversed (CholecInstanceSeg-linear $\rho_s{=}{+}0.33$, SAR-RARP50-linear $-0.11$). Under
E2E finetuning the loss ordering is largely restored: IN-1k, the lowest-loss backbone,
gives the best result on three of the four E2E settings. In short, pretraining loss tracks
downstream quality across our runs, but domain match can override it for frozen dense
prediction.

\begin{table}[t]
\centering
\caption{Downstream results per corpus (\rev{final pretraining checkpoint, epoch $100$}). Segmentation is mIoU
(\%); pose is mAP (\%). The final column is the Spearman correlation between pretraining loss
and the raw metric across all 15 checkpoints (more negative = loss is a better proxy).
Best corpus per row in \textbf{bold}.}
\label{tab:lejepa-downstream}
\begin{tabular}{llccccc}
\toprule
Task & Regime & LEMON & IN-1k & Mixture & Metric & $\rho_s$ (loss) \\
\midrule
CholecInstanceSeg & Frozen (linear) & 39.92 & 35.31 & \textbf{43.91} & mIoU & $+0.33$ \\
CholecInstanceSeg & E2E (DPT)       & 67.15 & \textbf{67.27} & 67.26 & mIoU & $-0.51$ \\
SAR-RARP50        & Frozen (linear) & 47.56 & 43.48 & \textbf{51.10} & mIoU & $-0.11$ \\
SAR-RARP50        & E2E (DPT)       & 72.09 & \textbf{73.29} & 72.85 & mIoU & $-0.67$ \\
\midrule
SurgPose          & Frozen          & \textbf{38.76} & 38.23 & 38.18 & mAP & $-0.26$ \\
SurgPose          & E2E             & 44.47 & \textbf{45.23} & 43.49 & mAP & $-0.74$ \\
PhaKIR            & Frozen          & 19.37 & \textbf{20.64} & 19.22 & mAP & $-0.70$ \\
PhaKIR            & E2E             & 37.77 & \textbf{41.28} & 39.81 & mAP & $-0.90$ \\
\bottomrule
\end{tabular}
\end{table}
\end{document}